\documentclass{article}
\usepackage{iclr2027_conference,times}

\usepackage{amsmath,amsfonts,bm}

\def\eqref#1{equation~\ref{#1}}

\def\1{\bm{1}}

\DeclareMathAlphabet{\mathsfit}{\encodingdefault}{\sfdefault}{m}{sl}
\SetMathAlphabet{\mathsfit}{bold}{\encodingdefault}{\sfdefault}{bx}{n}

\usepackage{amsmath,amsfonts}
\usepackage{graphicx}
\usepackage{subcaption}
\usepackage{booktabs}
\usepackage{microtype}
\usepackage[table,dvipsnames]{xcolor}
\usepackage{url}
\usepackage[hidelinks]{hyperref}
\hypersetup{pdftitle={From Stains to RGB: Revisiting Rendering for Cell Painting Generation}, pdfauthor={Jiajun Zhu, Hamza Bchir, Jianxin You, Hanchen Wang, Esma A\"imeur}}
\usepackage{wrapfig}
\usepackage{pifont}

\usepackage{makecell}
\usepackage{tabularx}
\usepackage{afterpage}
\usepackage{multirow}

\usepackage{enumitem}
\usepackage{amssymb}

\usepackage[most]{tcolorbox}

\newtcolorbox{grayformula}{
    colback=black!8,
    colframe=black!8,
    boxrule=0pt,
    arc=2pt,
    left=3pt,
    right=3pt,
    top=1pt,
    bottom=1pt,
    before skip=5pt,
    after skip=5pt
}

\newtcolorbox{blueformula}{
    colback=blue!5,
    colframe=blue!5,
    boxrule=0pt,
    arc=2pt,
    left=3pt,
    right=3pt,
    top=1pt,
    bottom=1pt,
    before skip=5pt,
    after skip=5pt
}

\tcbuselibrary{skins}
\usepackage{fontawesome5}

\newtcolorbox{findingbox}{
  enhanced,
  colback=white,
  colframe=black!55,
  boxrule=0.4pt,
  arc=1pt,
  boxsep=0pt,
  left=6pt, right=6pt,
  top=7pt, bottom=4pt,
  before skip=6pt,
  after skip=5pt,
  fontupper=\small,
  fonttitle=\small\bfseries,
  coltitle=black,
  title={\faIcon[regular]{lightbulb}\enspace Finding},
  attach boxed title to top left={
    xshift=6pt,
    yshift=-\tcboxedtitleheight/2
  },
  boxed title style={
    colback=white,
    boxrule=0pt,
    boxsep=0pt,
    left=4pt, right=4pt,
    top=0pt, bottom=0pt
  }
}

\newtcolorbox{implicationbox}{
  enhanced,
  colback=white,
  colframe=black!55,
  boxrule=0.4pt,
  arc=1pt,
  boxsep=0pt,
  left=6pt, right=6pt,
  top=7pt, bottom=4pt,
  before skip=6pt,
  after skip=5pt,
  fontupper=\small,
  fonttitle=\small\bfseries,
  coltitle=black,
  title={\faIcon{tools}\enspace Implication},
  attach boxed title to top left={
    xshift=6pt,
    yshift=-\tcboxedtitleheight/2
  },
  boxed title style={
    colback=white,
    boxrule=0pt,
    boxsep=0pt,
    left=4pt, right=4pt,
    top=0pt, bottom=0pt
  }
}

\title{From Stains to RGB: Revisiting Rendering for Cell Painting Generation}

\author{%
Jiajun Zhu$^{1}$\thanks{Corresponding author: \texttt{zhu.jiajun@umontreal.ca}}, Hamza Bchir$^{1}$, Jianxin You$^{1}$, Hanchen Wang$^{2}$, Esma A\"{i}meur$^{1}$ \\
$^{1}$Universit\'e de Montr\'eal \quad $^{2}$University of Technology Sydney
}

\iclrfinalcopy
\begin{document}

\maketitle

\begin{abstract}
Generating Cell Painting images requires balancing computational cost with biological utility. To reduce training costs, some existing approaches render multichannel fluorescence images into RGB and compress them using variational autoencoders (VAEs) pretrained on natural images for latent-space generation. Yet the separate effects of rendering and VAE compression on cellular feature recoverability and their implications for generative training remain unclear. Here we introduce CPGENeval, a benchmark that evaluates seven RGB rendering protocols and five VAEs across two datasets and compares pixel- and latent-space generation under a common training setup. Alongside FID, we measure whether cellular features computed from the original fluorescence channels can be recovered from RGB images and their VAE reconstructions, and whether generated images can be matched to real images of the same siRNA perturbation (perturbation retrieval). We find that (i) renderings that rank best by reconstruction FID (rFID) can leave native cellular features poorly recoverable; (ii) changing the rendering substantially changes generation FID (gFID) for the same generated samples, and even within a fixed rendering, gFID and perturbation retrieval can rank generators differently; and (iii) with appropriate rendering, RGB latent-space generation achieves stronger perturbation retrieval than pixel-space generation in Inception space, in substantially less training time. These findings call for reporting the rendering protocol with every FID, holding it fixed across compared models, and validating it with feature recovery and perturbation retrieval. Code is available at \url{https://github.com/j1ajunzhu/CP--GENeval}.
\end{abstract}

\section{Introduction}

Cell Painting uses multichannel fluorescence microscopy to characterize how cellular morphology changes in response to chemical or genetic perturbations~\citep{seal2025cell}. Cell Painting screens are costly at scale, and image coverage per experimental condition is often limited. Generative models are therefore being developed to simulate cellular morphological responses to perturbations and complement experimental screens. These methods draw on generative frameworks widely used in computer vision: GAN-based \textit{IMPA}~\citep{palma2025predicting} and \textit{Phenexplain}~\citep{lamiable2023revealing};
diffusion-based \textit{MorphoDiff}~\citep{MorphoDiff}, \textit{MorphDiff}~\citep{wang2025prediction}, \textit{MorphGen}~\citep{demirel2025morphgen}, and \textit{PhenDiff}~\citep{bourou2024phendiff};
bridge-based \textit{FreeBridge}~\citep{wang2026freebridge}; and flow-matching \textit{CellFlux}~\citep{cellfluxV1} with its extensions \textit{CellFluxV2}~\citep{zhang2026cellfluxv2} and \textit{CellFluxRL}~\citep{wu2026cellfluxrl}. Their practical value depends on the biological utility of their outputs and on the cost of training them.

Both depend on how Cell Painting images are represented. Cell Painting records each stain as a separate grayscale channel, giving complementary views of cellular structures, whereas pretrained natural-image variational autoencoders (VAEs) and the Inception network used by Fr\'echet Inception Distance (FID) typically expect RGB inputs. RGB rendering enables latent-space generation with pretrained VAEs~\citep{MorphoDiff} and FID-based evaluation and model selection~\citep{demirel2025morphgen}. Although the sensitivity of FID to image preprocessing is known for natural images~\citep{resizegan}, FID remains the standard image-side score in Cell Painting generation: of the eleven generators we survey, six compute FID on RGB renderings of multichannel data and two compute FID without stating the rendering (Appendix Table~\ref{tab:evaluation_scope_detail}). Native-channel alternatives either generate directly in pixel space, forgoing VAE compression~\citep{cellfluxV1,mit}, or encode each stain separately, so the latent grows with the number of stains~\citep{demirel2025morphgen}. \textbf{The representation thus shapes both the cellular information available to the generator and the cost of modeling it. In RGB latent-space pipelines, it also shapes evaluation: a single rendering protocol determines both the images encoded for training and the reference images for FID.}

\begin{figure}[!hbt]
    \centering
    \includegraphics[width=0.85\linewidth]{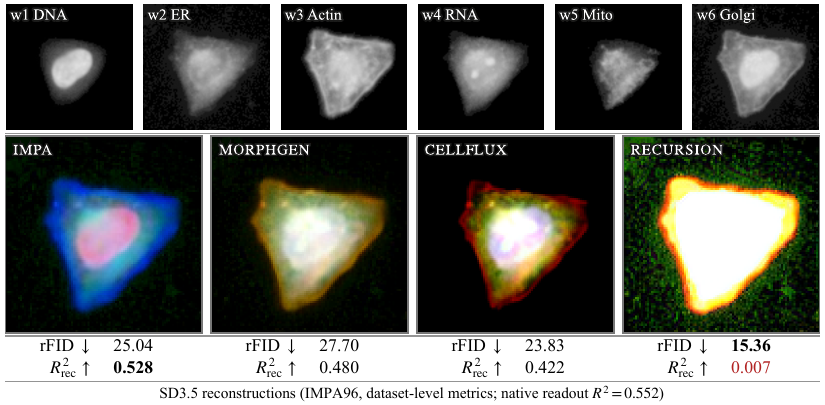}
\caption{\textbf{rFID can favor a rendering that obscures cellular detail.}
One IMPA96 cell: six native channels (top) and four of the seven RGB renderings (bottom), with dataset-level rFID and native readout ($R^2_{\mathrm{rec,radial}}$;
six-channel reference $0.552$) of SD3.5 reconstructions. \textsc{Recursion}'s fixed gains, calibrated for raw RxRx1 sites, saturate these preprocessed crops (63.68\% near-white pixels) and leave almost no native readout ({$R^2_{\mathrm{rec,radial}}$}$=0.007$), yet rFID ranks it first among all seven renderings for four of five VAEs. Bold: best; red: lowest $R^2_{\mathrm{rec,radial}}$.}
    \label{fig:protocols}
\end{figure}

Rendering protocols, however, differ in channel selection, intensity calibration, and mixing, which determine which stains appear in the RGB image, over what intensity range, and in which colors (Fig.~\ref{fig:protocols}, bottom row). Applied to IMPA-preprocessed U2OS crops (IMPA96), \textsc{Recursion}'s intensity gains, calibrated for RxRx1, produce large, nearly uniform bright regions that obscure the subcellular structure visible in the native channels (Fig.~\ref{fig:protocols}, top row). Yet this protocol yields the lowest reconstruction FID (rFID) among seven protocols for four of five VAEs. rFID compares reconstructions with an already-rendered reference and does not directly measure native cellular feature recoverability. For generation, we complement generation FID (gFID) with retrieval-based evaluation~\citep{kalinin2025versatile,wang2025prediction}, which measures how well generated profiles retrieve real images of the same perturbation, reported as mean average precision (mAP). Within a fixed rendering protocol, gFID and retrieval mAP can rank generators differently despite sharing frozen Inception features.

\begin{figure}[!t]
    \centering
    \includegraphics[width=1.0\linewidth]{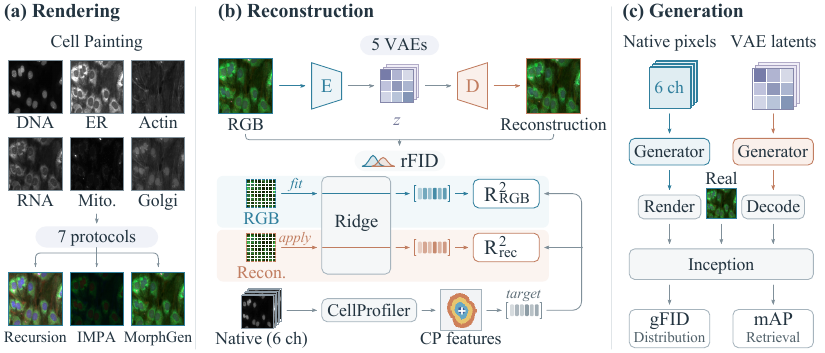}
    \caption{\textbf{CPGENeval evaluates each stage against an explicit reference.} (a) Seven protocols render the six stains to RGB. (b) Five frozen VAEs reconstruct each rendering. rFID compares inputs with reconstructions; a ridge regressor fitted on RGB inputs predicts native CellProfiler profiles and is applied unchanged to reconstructions ($R^2_{\mathrm{RGB}}$, $R^2_{\mathrm{rec}}$). (c) Pixel outputs are rendered and latent outputs decoded; gFID and siRNA retrieval compare them with real images under the same protocol and Inception features.}
    \label{fig:overview}
\end{figure}

We introduce CPGENeval, a benchmark for choosing representations and generators in Cell Painting generation (Fig.~\ref{fig:overview}). It standardizes seven rendering protocols, scores renderings and their VAE reconstructions against fixed native CellProfiler targets, and pairs matched-rendering gFID with siRNA retrieval, chance levels, and paired intervals. We apply it to 70 reconstruction configurations, 72 trained generators on two dataset settings, RxRx1 HUVEC sites at $512\times512$ (HUVEC512) and IMPA96, and released outputs from prior work. Table~\ref{tab:usage} lists the measure to use when choosing a rendering, a VAE or a generator. Using this benchmark, we make the following three contributions:
\enlargethispage{\baselineskip}
\begin{enumerate}[topsep=0pt, align=left, leftmargin=15pt, labelindent=0pt,
listparindent=\parindent, labelwidth=0pt, itemindent=!, itemsep=3pt, parsep=0pt]

\item \textbf{Rendering and reconstruction.} We separate rendering from VAE reconstruction by predicting fixed native radial profiles from RGB inputs and their VAE reconstructions, and identify renderings that rank best by rFID despite weak native cellular readout.

\item \textbf{Generation evaluation.} We isolate the effect of rendering on gFID by evaluating the same generated samples under all seven protocols, and show that changing the rendering substantially changes gFID. Pairing gFID with siRNA retrieval, we further show that even within a fixed rendering, the two can rank generators differently, as released models do on IMPA96.

\item \textbf{Training cost and retrieval.} We find that the best RGB latent configurations achieve stronger siRNA retrieval than native pixel-space generation in substantially less training time under most protocols, and that extended pixel-space training narrows this gap substantially but leaves it open under five of seven protocols.

\end{enumerate}

\section{Related Work}
\label{sec:related}
\begin{table}[t]
\centering
\providecommand{\yes}{\ding{51}}
\providecommand{\no}{\ding{55}}
\caption{Which measure serves each choice of rendering, VAE and generator. Native readout needs paired native images, so it scores real renderings and reconstructions but not generated images (--). Report rendering and feature space with every score.}
\label{tab:usage}
\footnotesize
\setlength{\tabcolsep}{4pt}
\begin{tabularx}{\linewidth}{@{}X>{\centering\arraybackslash}p{1.9cm}>{\centering\arraybackslash}p{3.1cm}>{\centering\arraybackslash}p{3.05cm}@{}}
\hline
{\textbf{(a) Reconstruction}} & {\textbf{CPGENeval}} & {\textbf{Fidelity metrics}} & {\textbf{Image statistics}} \\
& {{\scriptsize (native readout)}} & {{\scriptsize (rFID, PSNR, SSIM, LPIPS)}} & {{\scriptsize (entropy, near-black/white)}} \\
\hline
Reference (recon.\ target) & Native stains & Rendered RGB & Rendered RGB \\
\hline
Picks each dataset's published rendering & \yes & \no & \no \\
Ranks saturated renderings lowest & \yes & \no & Entropy only \\
Ranks VAEs (fixed rendering) & \yes & \yes & \no \\
\hline
\end{tabularx}
\par\vspace{5pt}
\begin{tabularx}{\linewidth}{@{}X>{\centering\arraybackslash}p{1.9cm}>{\centering\arraybackslash}p{3.1cm}>{\centering\arraybackslash}p{3.05cm}@{}}
\hline
{\textbf{(b) Generation}} & {\textbf{CPGENeval}} & {\textbf{gFID}} & {\textbf{siRNA retrieval}} \\
& {{\scriptsize (native readout)}} & & \\
\hline
Reference & Native stains & Pooled real images & Same-perturbation wells \\
\hline
Comparable across renderings & \yes & \no & \no \\
Tests perturbation correspondence & -- & \no & \yes \\
Compares generators (fixed rendering) & -- & \yes & \yes \\
\hline
\end{tabularx}
\end{table}

\paragraph{Sensitivity of FID.} FID estimates depend on preprocessing \citep{resizegan}, sample size \citep{effectivefid}, and the feature representation \citep{Kynkaanniemi2022,stein2023exposing}, and work on conditional GANs has proposed evaluations that account for the condition \citep{cGan,shmelkov2018good,devries2019evaluation}. These studies address natural RGB images. In Cell Painting pipelines built on RGB renderings, the rendering protocol can change scores without any change to the generator. We therefore compare generators under a matched rendering and pair gFID with siRNA retrieval \citep{kalinin2025versatile}, which tests correspondence to each perturbation.

\paragraph{Channel handling and compression.}
Latent-space generation with pretrained autoencoders \citep{VQVAE2,VQVAEcode,SD-1.4} reduces the cost of generative training, and Cell Painting pipelines reuse natural-image VAEs after rendering to RGB \citep{MorphoDiff}. Other approaches generate native channels in pixel space \citep{cellfluxV1,mit}, encode stains in groups or separately \citep{cropsal2025compressing,demirel2025morphgen}, or train Cell Painting-specific VAEs \citep{zhang2026cellfluxv2}. Compressing Biology \citep{cropsal2025compressing} evaluates reconstruction by the Stable Diffusion VAE on grouped channels of JUMP images. CPGENeval instead varies both the rendering and the VAE, separates their effects against native targets, and compares latent-space with pixel-space generation under a common training setup.

\section{Preliminaries}

\subsection{Multichannel-to-RGB Rendering}
\label{sec:rendering}

A rendering protocol $R_\rho$ maps an 8-bit multichannel image $x$ to an RGB image $y_\rho=R_\rho(x)$ at the same spatial resolution, $R_\rho:\{0,\ldots,255\}^{C\times H\times W} \to\{0,\ldots,255\}^{3\times H\times W}$.
Our inputs have $C=6$ stains in RxRx1 order:
DNA, ER, Actin, RNA, Mito, and Golgi.
We evaluate seven source-derived protocols, written in small capitals to distinguish them from the italicized source models (e.g., \textsc{CellFlux} is the rendering released with \textit{CellFlux}).
They differ in three main choices (Appendix Table~\ref{tab:rendering_recipes}):
\emph{selection} (\textsc{IMPA} and \textsc{FreeBridge} keep three stains; \textsc{MorphDiff} and \textsc{CellCLIP} drop Golgi), \emph{mixing} (stacking or weighted combination), and \emph{calibration} (fixed, image-adaptive, or none).

\textbf{Fixed versus adaptive calibration.} \textsc{Recursion} and \textsc{CellCLIP} use fixed per-stain upper bounds, $\bar{x}_k=\min(x_k/h_k,1)$, mapping all intensities above $h_k$ to $1$.
\textsc{CellFlux} applies a fixed affine map.
\textsc{FreeBridge}, \textsc{MorphGen}, and \textsc{MorphDiff} instead rescale each image, before or after mixing;
\textsc{IMPA} adds no calibration at the RGB mapping stage.
Fixed calibrations are tied to the intensity regime of their original inputs: raw RxRx1 sites for \textsc{Recursion} and IMPA-preprocessed crops for \textsc{CellFlux}.
On differently preprocessed data they can saturate or suppress intensities (Fig.~\ref{fig:protocols}).

\subsection{Reconstruction and Generation}

Conditional generation samples cell images given a condition $c$, such as perturbation information or a reference image~\citep{demirel2025morphgen,zhang2026cellfluxv2}.
In our experiments, $c$ denotes the siRNA identity, which is mapped to a learned embedding.

Existing approaches follow three channel-handling strategies: (i)~\emph{direct multichannel pixel-space generation}, as in \textit{CellFlux}~\citep{cellfluxV1} and \textit{MiT}~\citep{mit}; (ii)~\emph{RGB rendering followed by VAE encoding}, as in \textit{MorphoDiff}~\citep{MorphoDiff}; and (iii)~\emph{grouped or per-stain encoding}, used for reconstruction in \textit{Compressing Biology}~\citep{cropsal2025compressing} and for generation in \textit{MorphGen}~\citep{demirel2025morphgen}. The third strategy supports multichannel outputs without first mixing the stains into RGB. Our main comparison uses a shared backbone family for strategies (i) and (ii).

With $y_\rho=R_\rho(x)$, encoder $E$, and decoder $D$, RGB reconstruction, pixel-space generation followed by rendering, and RGB latent generation are expressed as:

\begin{subequations}\label{eq:generation}
\begin{align}
\hat{y}_\rho   &= D\big(E(y_\rho)\big),
               && \text{(reconstruction)} \label{eq:reconstruction}\\
\tilde{y}_\rho &= R_\rho(\tilde{x}), \quad \tilde{x} \sim p_\theta(x \mid c),
               && \text{(pixel-space generation)} \label{eq:pixel-gen}\\
\tilde{y}_\rho &= D(\tilde{z}), \quad \tilde{z} \sim p_\theta(z \mid c),
               && \text{(latent-space generation)} \label{eq:latent-gen}
\end{align}
\end{subequations}

\subsection{Evaluation}
\label{sec:prelim-evaluation}

Let $X_{\mathrm{rec}}$ and $X_{\mathrm{eval}}$ denote the multichannel images used for reconstruction and generation evaluation, with $R_\rho$, $E$, and $D$ applied to each image, and let $\mathrm{FID}(A,B)$ denote the Fr\'echet Inception Distance between image sets $A$ and $B$~\citep{heusel2017gans,szegedy2016rethinking}. For protocol $\rho$,
\begin{equation}
\mathrm{rFID}_\rho
  = \mathrm{FID}\big(R_\rho(X_{\mathrm{rec}}),\; D\circ E\circ R_\rho(X_{\mathrm{rec}})\big),
\qquad
\mathrm{gFID}_\rho
  = \mathrm{FID}\big(R_\rho(X_{\mathrm{eval}}),\; \tilde{Y}_\rho\big),
\label{eq:fid-definitions}
\end{equation}
where $\tilde{Y}_\rho$ is the set of generated images $\tilde{y}_\rho$ from Eq.~\ref{eq:pixel-gen} or Eq.~\ref{eq:latent-gen}. Both scores compare against rendered references. Changing the protocol therefore changes both distributions, and neither score can detect information that rendering removes, such as discarded stains or saturated regions.

We pair each score with a measure whose ground truth does not depend on the rendering. For reconstruction, a ridge regressor predicts CellProfiler radial intensity profiles, measured on the six native stains~\citep{carpenter2006cellprofiler}, from grid statistics of the rendered RGB image. Evaluating it on rendered inputs and, unchanged, on their reconstructions gives $R^2_{\mathrm{RGB}}$ and $R^2_{\mathrm{rec}}$ (Section~\ref{sec:low_rfid_cell_features}). For generation, the mean Inception profile of each siRNA's generated images queries the real evaluation wells, and mAP~\citep{kalinin2025versatile} scores how highly wells of the same siRNA rank. Retrieval uses the same features as gFID but tests correspondence to each perturbation, which pooled gFID does not assess (Section~\ref{sec:generation}). A regressor fitted on the native channels and retrieval with real training profiles as queries provide reference values.
\section{Reconstruction Fidelity Is Not Feature Recoverability}
\label{sec:low_rfid_cell_features}

We examine whether \textbf{selection by rFID and per-image fidelity metrics favors stronger native readout} among RGB renderings and VAEs. These metrics evaluate reconstruction against a rendered RGB \textbf{reference}, comparing each image before and after the VAE. Because they need RGB inputs on both sides, the six stains cannot serve as their reference, and a rendering that discards stain signal is not penalized. Native readout instead assesses the predictability of radial intensity profiles of the original stains from RGB; these targets are measured once and do not depend on the rendering.

\paragraph{Experimental design.}
We evaluate five frozen natural-image VAEs: the SD1.4 autoencoder~\citep{SD-1.4}, its MSE fine-tune SD ft-MSE~\citep{sd-vae-ft-mse}, SDXL~\citep{podell2024sdxl}, SD3.5~\citep{esser2024scaling,SD3.5}, and FLUX.1~\citep{flux}. Rendered inputs and their reconstructions are assessed against the same native targets: 24 CellProfiler radial intensity fractions, four per stain, describing fluorescence within nuclear and perinuclear regions rather than directly measuring cell shape~\citep{carpenter2006cellprofiler}; Table~\ref{tab:compact_stage_readout} and Appendix~\ref{app:native-cp-readout} extend the readout to 108 targets in four families. A separate ridge reader predicts these targets from RGB patch statistics for each dataset--protocol pairing. Each experimental batch is held out in turn. We fit regressors on RGB inputs from the remaining batches and apply them unchanged to paired RGB inputs and VAE reconstructions in the held-out batch. Prediction $R^2$, averaged across the targets of each family, is reported as $R^2_{\mathrm{RGB}}$ and $R^2_{\mathrm{rec}}$, with the family as a subscript (e.g., $R^2_{\mathrm{rec,radial}}$). Besides rFID, we score reconstructions with PSNR, SSIM and LPIPS. Appendix~\ref{app:native-cp-readout} details feature extraction, regressor training, hierarchical bootstrap intervals, and reader and image-size checks.

\begin{table}[t]
\centering
\caption{Fidelity metrics agree with the native readout on the VAE but not on the rendering, which is their reference. (a) $R^2_{\mathrm{rec}}$ of each selector's choices among 7 renderings per VAE (red: loss or another pick) and $\bar\tau_b$, mean Kendall $\tau_b$ with the readout (bold: $p<0.05$; under ``Choose rendering'', with the Pooled readout). Pooled: native-supported targets only (98 and 63 of 108; Appendix~\ref{app:native-cp-readout}). (b) $\tau_b$ with image statistics (selection: Appendix Table~\ref{tab:pixel_stats}); Saturated: VAEs picking over 25\% near-black or near-white (same counts at 50\%). (c) $R^2_{\mathrm{RGB}}$ over 11 reader and image-size settings.}
\label{tab:compact_stage_readout}
\definecolor{TauNeg}{HTML}{C8473F}
\small
\setlength{\tabcolsep}{1.5pt}
\renewcommand{\arraystretch}{1.1}
\begin{tabular}{@{}ll@{\hspace{6pt}}cccccc@{\hspace{5.4pt}}|@{\hspace{5.4pt}}ccccc@{}}
\hline
{\textbf{(a)} \textit{HUVEC512}} & \multicolumn{7}{c@{\hspace{5.4pt}}|@{\hspace{5.4pt}}}{\textbf{Choose rendering: $R^2_{\mathrm{rec}}$ of the choice, and $\bar\tau_b$}} & \multicolumn{5}{c}{\textbf{Choose VAE: $\bar\tau_b$}} \\
{\textbf{Selector}} & {Most chosen} & {Int.} & {Rad.} & {Tex.} & {Gran.} & {Pooled} & {$\bar\tau_b$} & {Int.} & {Rad.} & {Tex.} & {Gran.} & {Pooled} \\
\hline
Native readout & \textsc{Recursion} 5/5 & 0.70 & 0.64 & 0.34 & 0.20 & 0.48 & -- & -- & -- & -- & -- & -- \\
rFID $\downarrow$ & \textcolor{TauNeg}{\textsc{MorphGen}} 2/5 & \cellcolor{TauNeg!11}0.52 & \cellcolor{TauNeg!9}0.50 & \cellcolor{TauNeg!9}0.27 & \cellcolor{TauNeg!11}0.15 & \cellcolor{TauNeg!9}0.38 & $-$0.03 & \textbf{+0.54} & \textbf{+0.54} & \textbf{+0.57} & \textbf{+0.60} & \textbf{+0.57} \\
PSNR $\uparrow$ & \textcolor{TauNeg}{\textsc{CellFlux}} 5/5 & \cellcolor{TauNeg!27}0.28 & \cellcolor{TauNeg!33}0.17 & \cellcolor{TauNeg!24}0.16 & \cellcolor{TauNeg!34}0.05 & \cellcolor{TauNeg!28}0.18 & \textbf{\boldmath$-$0.33} & \textbf{+0.86} & \textbf{+0.74} & \textbf{+0.83} & \textbf{+0.40} & \textbf{+0.66} \\
SSIM $\uparrow$ & \textcolor{TauNeg}{\textsc{CellFlux}} 4/5 & \cellcolor{TauNeg!21}0.37 & \cellcolor{TauNeg!28}0.24 & \cellcolor{TauNeg!19}0.19 & \cellcolor{TauNeg!27}0.08 & \cellcolor{TauNeg!22}0.24 & $-$0.22 & \textbf{+0.86} & \textbf{+0.74} & \textbf{+0.83} & \textbf{+0.40} & \textbf{+0.66} \\
LPIPS $\downarrow$ & \textcolor{TauNeg}{\textsc{CellFlux}} 5/5 & \cellcolor{TauNeg!27}0.28 & \cellcolor{TauNeg!33}0.17 & \cellcolor{TauNeg!24}0.16 & \cellcolor{TauNeg!34}0.05 & \cellcolor{TauNeg!28}0.18 & \textbf{\boldmath$-$0.68} & \textbf{+0.71} & \textbf{+0.66} & \textbf{+0.80} & \textbf{+0.60} & \textbf{+0.69} \\
\hline
\textit{IMPA96} & & & & & & & & & & & & \\
\hline
Native readout & \textsc{IMPA} 4/5 & 0.72 & 0.52 & 0.32 & 0.19 & 0.52 & -- & -- & -- & -- & -- & -- \\
rFID $\downarrow$ & \textcolor{TauNeg}{\textsc{Recursion}} 4/5 & \cellcolor{TauNeg!31}0.23 & \cellcolor{TauNeg!33}0.14 & \cellcolor{TauNeg!37}0.06 & \cellcolor{TauNeg!15}0.13 & \cellcolor{TauNeg!25}0.23 & $-$0.10 & +0.17 & +0.29 & +0.23 & +0.26 & +0.29 \\
PSNR $\uparrow$ & \textcolor{TauNeg}{\textsc{Recursion}} 4/5 & \cellcolor{TauNeg!32}0.21 & \cellcolor{TauNeg!35}0.12 & \cellcolor{TauNeg!40}0.04 & \cellcolor{TauNeg!19}0.11 & \cellcolor{TauNeg!27}0.20 & $-$0.16 & \textbf{+0.40} & \textbf{+0.63} & \textbf{+0.46} & \textbf{+0.54} & \textbf{+0.57} \\
SSIM $\uparrow$ & \textcolor{TauNeg}{\textsc{Recursion}} 5/5 & \cellcolor{TauNeg!39}0.09 & \cellcolor{TauNeg!42}0.04 & \cellcolor{TauNeg!45}$-$0.02 & \cellcolor{TauNeg!20}0.10 & \cellcolor{TauNeg!33}0.14 & \textbf{\boldmath$-$0.37} & \textbf{+0.37} & \textbf{+0.60} & \textbf{+0.43} & \textbf{+0.51} & \textbf{+0.54} \\
LPIPS $\downarrow$ & \textcolor{TauNeg}{\textsc{Recursion}} 4/5 & \cellcolor{TauNeg!31}0.23 & \cellcolor{TauNeg!33}0.14 & \cellcolor{TauNeg!37}0.06 & \cellcolor{TauNeg!15}0.13 & \cellcolor{TauNeg!25}0.23 & \textbf{\boldmath$-$0.31} & \textbf{+0.37} & \textbf{+0.49} & \textbf{+0.43} & \textbf{+0.63} & \textbf{+0.54} \\
\hline
\end{tabular}
\par\vspace{6pt}
{\small\setlength{\tabcolsep}{2.8pt}
\begin{tabular*}{\linewidth}{@{\extracolsep{\fill}}llccc@{\hspace{6pt}}c@{\hspace{10pt}}ccc@{\hspace{6pt}}c@{}}
\hline
\multicolumn{2}{@{}l}{\textbf{(b) Image statistics}} & \multicolumn{4}{c}{\textbf{HUVEC512}} & \multicolumn{4}{c}{\textbf{IMPA96}} \\
& & \multicolumn{3}{c}{Rank correlation ($\tau_b$)} & {Saturated} & \multicolumn{3}{c}{Rank correlation ($\tau_b$)} & {Saturated} \\
\multicolumn{2}{@{}l}{\textbf{Selector}} & {Entropy} & {Black} & {White} & {$>$25\%} & {Entropy} & {Black} & {White} & {$>$25\%} \\
\hline
Native readout & Int. & +0.31 & $-$0.50 & $-$0.07 & 0/5 & +0.35 & +0.41 & $-$0.75 & 0/5 \\
 & Rad. & +0.75 & $-$0.79 & +0.37 & 0/5 & +0.52 & +0.28 & $-$0.73 & 0/5 \\
 & Tex. & +0.43 & $-$0.54 & +0.05 & 0/5 & +0.35 & +0.30 & $-$0.60 & 0/5 \\
 & Gran. & +0.62 & $-$0.62 & +0.24 & 0/5 & +0.16 & +0.18 & $-$0.52 & 0/5 \\
 & Pooled & +0.52 & $-$0.71 & +0.14 & 0/5 & +0.37 & +0.31 & $-$0.70 & 0/5 \\
\hline
Fidelity metric & rFID $\downarrow$ & $-$0.20 & +0.12 & $-$0.20 & 1/5 & $-$0.54 & $-$0.26 & +0.14 & 4/5 \\
 & PSNR $\uparrow$ & $-$0.81 & +0.62 & $-$0.81 & 5/5 & $-$0.56 & $-$0.35 & +0.28 & 4/5 \\
 & SSIM $\uparrow$ & $-$0.70 & +0.50 & $-$0.77 & 4/5 & $-$0.66 & $-$0.33 & +0.60 & 5/5 \\
 & LPIPS $\downarrow$ & $-$0.81 & +0.81 & $-$0.43 & 5/5 & $-$0.68 & $-$0.24 & +0.47 & 4/5 \\
\hline
\end{tabular*}}
\par\vspace{6pt}
{\small\setlength{\tabcolsep}{4pt}
\begin{tabular*}{\linewidth}{@{\extracolsep{\fill}}lcccc@{}}
\hline
{\textbf{(c) Rendering by $R^2_{\mathrm{RGB}}$}} & {Published top} & {Saturated last} & {Native HUVEC512} & {Native IMPA96} \\
\hline
Intensity & 4/11 & 5/11 & 0.90 & 0.86 \\
Radial & 10/11 & 11/11 & 0.66 & 0.55 \\
Texture & 3/11 & 4/11 & 0.47 & 0.36 \\
Granularity & 3/11 & 11/11 & 0.25 & 0.25 \\
Pooled & 3/11 & 11/11 & 0.58 & 0.61 \\
\hline
\end{tabular*}}

\end{table}

\paragraph{Low rFID can reflect fidelity to an altered reference.}
Natural-image VAEs can closely match the Inception feature statistics of rendered HUVEC512 images without Cell Painting-specific fine-tuning.
FLUX.1 records rFID below 1 under five HUVEC512 protocols.
It also has the lowest rFID under five of seven protocols in each dataset, with SD3.5 leading under the other two (Appendix Tables~\ref{tab:compact_stage_readout_detail} and~\ref{tab:compact_stage_readout_detail_impa}).
This agreement can persist even when rendering obscures intracellular detail.
\textsc{Recursion} leaves an average of 63.68\% of pixels near-white when transferred to IMPA96 (Appendix Table~\ref{tab:rendering_pixel_stats}).
These bright regions persist after SD3.5 reconstruction (Appendix Figs.~\ref{fig:reconstruction-impa-1} and~\ref{fig:reconstruction-impa-2}), yet rFID ranks this rendering first for four of five VAEs, including SD3.5 (15.36 vs.\ 25.04 under \textsc{IMPA}).

\textsc{CellFlux} illustrates the opposite intensity extreme.
Its HUVEC512 renderings average 99.63\% near-black pixels, yet SDXL gives this protocol the lowest rFID among the seven renderings (1.43).

\begin{findingbox}
\textbf{Looks worst, scores best.}
Under protocol transfer, renderings that obscure cellular detail become easy \textbf{references} to reconstruct and can rank first by fidelity metrics that cannot measure the original stains.
\end{findingbox}

\paragraph{Native readout separates rendering from reconstruction.}
\textsc{Recursion} ranks last by RGB readout on IMPA96 ({$R^2_{\mathrm{RGB,radial}}$}$=0.041$), while \textsc{IMPA} ranks first (0.558, against 0.552 for the six native channels).
The same \textsc{Recursion} protocol, whose gains were calibrated for RxRx1, nearly matches the six-channel radial readout on HUVEC512 (0.652 vs.\ 0.658), so the same gains preserve native signal on the data they were calibrated for and remove it on IMPA96.
The highest $R^2_{\mathrm{rec,radial}}$ among the five VAEs stays within 0.03 of $R^2_{\mathrm{RGB,radial}}$ in all 14 dataset--protocol settings.
Even the reconstructions with the highest readout scores remain weak when their RGB inputs have weak readout.
\paragraph{rFID-based selection differs within and across renderings.}
\leavevmode{The} VAE chosen by rFID has the highest $R^2_{\mathrm{rec,radial}}$ in 11 of 14 dataset--protocol settings, with a maximum observed shortfall of 0.050 from the best VAE (Appendix Tables~\ref{tab:compact_stage_readout_detail}--\ref{tab:compact_stage_readout_detail_impa}).
The agreement falls to 2 of 10 dataset--VAE settings when choosing the rendering for a given VAE.
Five settings show complete ranking reversals, in which the lowest-rFID rendering has the lowest $R^2_{\mathrm{rec,radial}}$, falling 0.430--0.520 short of the best rendering. PSNR, SSIM~\citep{wang2004ssim} and LPIPS~\citep{zhang2018lpips} select renderings that are over half near-black or near-white under 4--5 of 5 VAEs, because each rendering is its own \textbf{reference}.
Renderings should therefore be checked against native targets before rFID is used to compare VAE reconstructions.

\paragraph{Native readout selects published renderings; fidelity metrics rank VAEs.}
\leavevmode{Native readout evaluates a rendering by the native signal it retains, before any VAE. Among the four families, radial targets give the most stable choice across readers and image sizes (Table~\ref{tab:compact_stage_readout}c): the rendering with the highest $R^2_{\mathrm{RGB,radial}}$ is a protocol that a published generator uses on that dataset (\textsc{Recursion} or \textsc{MorphGen} on HUVEC512, \textsc{IMPA} or \textsc{CellFlux} on IMPA96) in 10 of 11 settings and saturated renderings (over 25\% of pixels near-black or near-white) rank last in all 11, whereas fidelity metrics choose a published protocol in 0--4 of 10 dataset--VAE settings. With the rendering fixed, every VAE has the same \textbf{reference}, and the readout ranks VAEs in the same direction as PSNR, SSIM and LPIPS (mean Kendall $\tau_b$ 0.49--0.74); choosing by these metrics loses at most 0.050 of $R^2_{\mathrm{rec,radial}}$.}

\begin{implicationbox}
\textbf{Evaluate the rendering first.} Use the CPGENeval native readout to evaluate the RGB rendering before comparing VAE reconstructions.
\end{implicationbox}
\section{Native Readout Guides Generation but gFID Can Mislead}
\label{sec:generation}

We next ask whether the rendering chosen by the native readout carries over to generation and whether choosing generators by gFID favors stronger siRNA retrieval once the rendering is fixed.
Pooled gFID compares generated and real images without condition labels;
retrieval tests how highly each generated condition profile ranks real wells of the same siRNA.

\begin{figure}[!t]
    \centering
    \includegraphics[width=0.85\linewidth]{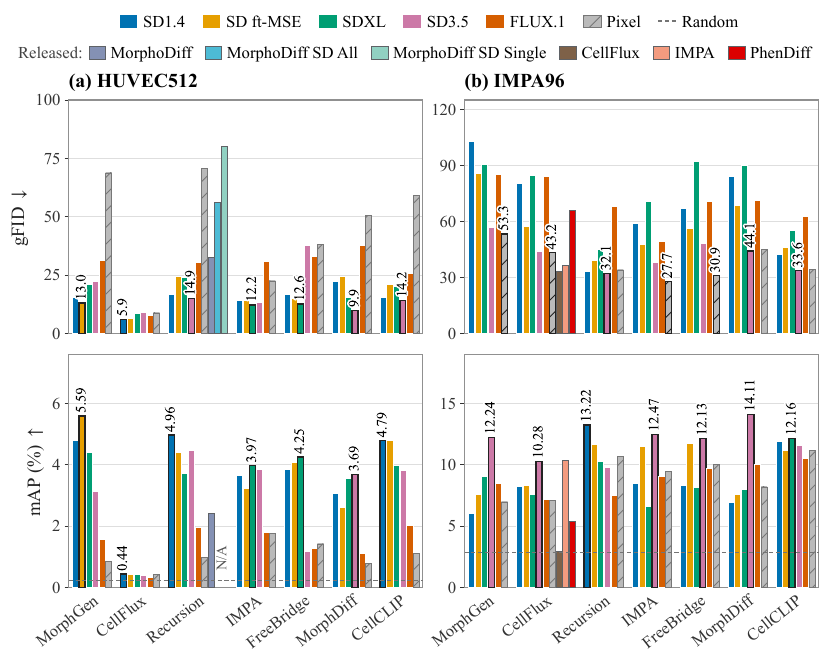}
    \caption{\textbf{gFID shifts with the rendering and can disagree with siRNA retrieval.}
    (a) HUVEC512; (b) IMPA96.
    Outlined bars mark the best score among five RGB latent generators and one six-channel pixel generator within each protocol at 100k updates.
    Dashed lines indicate random-label retrieval.
    Released baselines use their corresponding rendering protocols and retain their original training scopes.
    \textit{MorphoDiff}'s unconditional SD All and SD Single variants have no siRNA retrieval score (N/A).
    \textit{CellFlux}, \textit{IMPA}, and \textit{PhenDiff} results use image pools distributed with the \textit{CellFlux} release.}
    \label{fig:generation-view}
\end{figure}

\paragraph{Experimental design.}
For each dataset, we train 35 RGB latent-space generators, one for each pairing of the seven rendering protocols with the five frozen natural-image VAEs, and one six-channel pixel-space generator whose outputs are rendered under all seven protocols.
All generators use a DeCo-inspired backbone with representation-specific adaptations~\citep{ma2026deco}, are trained for 100k updates with one seed per configuration, and are sampled from non-EMA weights using 50 Euler steps without classifier-free guidance.
On HUVEC512, training uses batches 01--16 and evaluation covers 1,032 siRNA conditions from held-out batches 17--24~\citep{rxrx1dataset}.
On IMPA96, evaluation uses the 100-perturbation subset released with \textit{CellFlux}~\citep{cellfluxV1}, whose test crops share wells and source sites with training.
IMPA96 retrieval therefore measures condition correspondence within this benchmark, while the HUVEC512 comparison tests that correspondence across held-out batches.
Paired bootstrap intervals for the retrieval differences below are reported in Appendix Table~\ref{tab:generation-paired-map}.
Besides Inception, we compute the Fr\'echet distance (FD) and retrieval with ConvNeXt, CLIP and DINOv2~\citep{liu2022convnet,radford2021learning,oquab2024dinov2,stein2023exposing} and with two microscopy encoders, OpenPhenom~\citep{kraus2024masked} on HUVEC512 and uniDINO~\citep{morelli2025unidino} on IMPA96.

\begin{table}[t]
\centering
\caption{The native readout anticipates which rendering trains generators that retrieve better, and fidelity metrics do not. Mean Kendall $\tau_b$ on HUVEC512 with the VAE fixed between each selector's ranking of the seven renderings and the held-out mAP of their generators (ranks only: each rendering has its own real reference). Selectors use only real images and reconstructions. Bold: $p<0.05$.}
\label{tab:readout_generation}
\footnotesize\setlength{\tabcolsep}{4pt}
\renewcommand{\arraystretch}{1.12}
\begin{tabular*}{\linewidth}{@{\extracolsep{\fill}}lccccc@{}}
\hline
& \multicolumn{5}{c}{\textbf{Retrieval mAP of generated images}} \\
{\textbf{Selector (real images)}} & {Inception} & {ConvNeXt} & {CLIP} & {DINOv2} & {OpenPhenom} \\
\hline
$R^2_{\mathrm{RGB,radial}}$ & \textbf{+0.58} & \textbf{+0.31} & \textbf{+0.60} & \textbf{+0.81} & \textbf{+0.52} \\
rFID $\downarrow$ & $-$0.01 & +0.14 & $-$0.10 & $-$0.05 & \textbf{\boldmath$-$0.30} \\
PSNR $\uparrow$ & \textbf{\boldmath$-$0.35} & $-$0.16 & \textbf{\boldmath$-$0.60} & \textbf{\boldmath$-$0.39} & \textbf{\boldmath$-$0.60} \\
SSIM $\uparrow$ & $-$0.24 & $-$0.05 & \textbf{\boldmath$-$0.49} & $-$0.28 & \textbf{\boldmath$-$0.49} \\
LPIPS $\downarrow$ & \textbf{\boldmath$-$0.50} & \textbf{\boldmath$-$0.31} & \textbf{\boldmath$-$0.64} & \textbf{\boldmath$-$0.66} & \textbf{\boldmath$-$0.71} \\
\hline
\end{tabular*}
\end{table}

\paragraph{The readout anticipates which rendering generates better.} The readout scores renderings on real images alone ($R^2_{\mathrm{RGB,radial}}$), yet on HUVEC512 its ranking agrees with how well the generators trained on each rendering retrieve their perturbations in held-out batches (Table~\ref{tab:readout_generation}). Retrieval mAP is how image-based profiling tests whether profiles of one perturbation form a consistent signature~\citep{kalinin2025versatile}, so the agreement concerns perturbation-specific signal. It holds in all five feature spaces including OpenPhenom, while fidelity metrics show no relation or the reverse. PSNR and LPIPS choose \textsc{CellFlux} for every VAE, and its generators retrieve at most 0.44\% mAP in Inception space against 3.9\% on average for \textsc{Recursion}. Generated images have no paired native image, so the readout acts on generation only through this choice. Without training any generator, the readout gives the published choice in 10 of 11 settings (Table~\ref{tab:compact_stage_readout}c) and, on HUVEC512, a rendering whose generators retrieve above average. On IMPA96, whose test crops share fields of view with training, the relation does not appear in the four natural-image spaces (Appendix Table~\ref{tab:readout_generation_full}).

\paragraph{Rendering changes the score of the same generator.}
Changing the evaluation rendering moves the pixel-space generator's gFID from 8.8 to 70.6 on HUVEC512 and from 27.7 to 53.3 on IMPA96 (Fig.~\ref{fig:generation-view}).
For each dataset, the seven Pixel bars use the same generated samples and real images, with both rendered under each protocol in turn.

\paragraph{On IMPA96, gFID favors the weaker released model.} Selecting by gFID among the three released IMPA96 image pools~\citep{cellfluxV1} would pick \textit{CellFlux} (33.02), ahead of \textit{IMPA} (36.14). Retrieval reverses this order: \textit{IMPA} reaches 10.35\% mAP compared with 2.95\% for \textit{CellFlux}, close to random at 2.7\% (Fig.~\ref{fig:generation-view}b), a difference of 7.39 percentage points. The reversal holds in every tested feature space, including CellProfiler targets on six-channel images regenerated from released checkpoints, where \textit{CellFlux} retrieves near chance (Appendix Table~\ref{tab:multispace_reversal}).

\paragraph{Shared features, reversed rankings.}
gFID and siRNA retrieval use the same rendering and a shared frozen Inception feature extractor, yet they can rank generators in opposite orders.
Under \textsc{IMPA} on IMPA96, gFID favors the pixel-space generator over the SD3.5 latent generator (27.74 vs.\ 38.41), but retrieval favors SD3.5 (12.47\% vs.\ 9.44\% mAP; Fig.~\ref{fig:generation-view}b).
The retrieval advantage is 3.03 percentage points.
Point-estimate rankings show this pixel--latent reversal under four of the seven IMPA96 protocols.
Outside Inception, these and the VAE reversal below persist in only 8 of their 20 cases (Appendix Table~\ref{tab:multispace_reversal}), so unlike the released models they depend on the feature space.
The best latent configurations lead on both criteria on HUVEC512, although retrieval is nearly tied under \textsc{CellFlux}.
Of the 105 HUVEC512 within-rendering contrasts, the 62 with intervals excluding zero agree with gFID in all but one.
Pooled gFID ignores condition labels, so a closer match to the overall distribution can coexist with weaker perturbation correspondence.

\paragraph{VAE choice mostly agrees.} Restricting the comparison to latent generators reveals more agreement: the lowest-gFID VAE also retrieves best in five of seven protocols on each dataset. The exceptions are \textsc{Recursion} and \textsc{CellCLIP}. Under \textsc{Recursion} on IMPA96, gFID favors SD3.5 over SD1.4 (32.08 vs.\ 33.35; Fig.~\ref{fig:generation-view}), yet SD1.4 retrieves 3.39 percentage points better.

\begin{findingbox}
\textbf{The readout guides the rendering and gFID alone cannot pick the generator.}
On HUVEC512, renderings that the readout ranks higher tend to train generators that retrieve better on held-out batches. With the rendering fixed, the lowest-gFID model can still retrieve worse, as released models do on IMPA96.
\end{findingbox}

\begin{implicationbox}
\textbf{Choose the rendering by the readout before training generators.} Then compare the generators trained under that rendering by siRNA retrieval as well as gFID.
\end{implicationbox}

\section{The Latent Advantage Is Mostly Training Speed}
\label{sec:training_cost}

\begin{figure}[!b]
    \centering
    \includegraphics[width=0.72\linewidth]{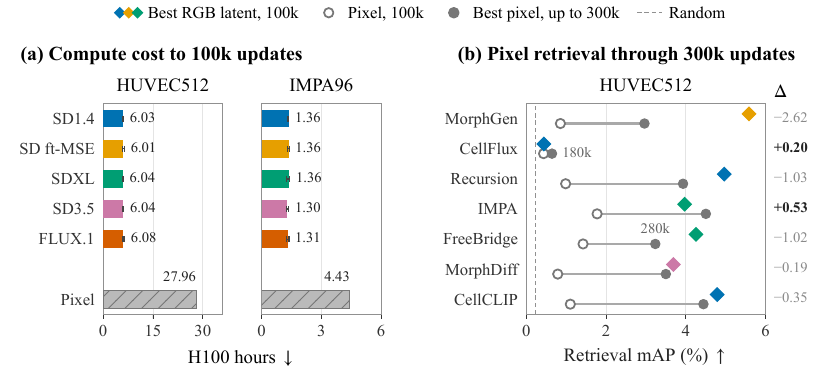}
\caption{\textbf{RGB latent generators reach stronger retrieval with less training.}
(a) H100 hours to 100k updates; latent times include VAE encoding (median per VAE).
(b) HUVEC512 retrieval: best RGB latent at 100k (diamonds, VAE colors), pixel at 100k (open circles), and best pixel checkpoint per protocol through 300k (filled circles, labeled if before 300k). Dashed line: random. $\Delta$: best pixel mAP through 300k minus best latent mAP at 100k, in percentage points; positive values (bold) mark protocols where pixel training overtakes.}
\label{fig:training-routes}
\end{figure}

RGB latent generators reuse pretrained natural-image VAEs but fix the rendering before training; native pixel generators produce all six channels and leave the rendering open afterwards, so their outputs can still be checked against native features. At 100k updates, the best RGB latent configurations achieve stronger retrieval under most protocols (Section~\ref{sec:generation}).

\paragraph{Latent generators take less time per update.}
Both routes share the backbone family, learning rate, batch size, and conditioning, and the pixel generator is the larger of the two (134.5M vs.\ about 108.5M parameters). Including VAE encoding, RGB latent generators reach 100k updates in about a fifth of the native pixel training time on HUVEC512 (6.01--6.08 vs.\ 27.96 H100 hours) and under a third on IMPA96 (1.30--1.36 vs.\ 4.43 hours; Fig.~\ref{fig:training-routes}a). Encoding runs once per VAE and rendering, and later updates reuse the cached latents, so longer latent-space runs add only training time. Most of the pixel cost lies in decoding six channels at full resolution (Appendix~\ref{app:generator-profiling}). At this budget the retrieval gap is wide: under \textsc{MorphGen}, SD ft-MSE reaches 5.59\% mAP at a gFID of 13.0, against 0.85\% and 68.8 for the pixel generator (Fig.~\ref{fig:generation-view}). Only under \textsc{CellFlux}, whose HUVEC512 renderings are almost entirely black, do all generators retrieve alike, below 0.5\%.

\paragraph{Longer pixel training narrows the gap.}
We extend the HUVEC512 pixel generator to 300k updates and evaluate every checkpoint under all seven protocols (Fig.~\ref{fig:training-routes}b). Pixel retrieval keeps improving and is still rising under five protocols when training stops. Its best checkpoint overtakes the best 100k latent configuration under \textsc{CellFlux} and \textsc{IMPA} and trails under the other five, by less than half a point under \textsc{MorphDiff} and \textsc{CellCLIP} and most under \textsc{MorphGen}. Most of the latent lead at 100k thus closes with longer training, but the pixel route needs about 14 times the compute of a latent run to get there.

\begin{findingbox}
\textbf{A head start at a fraction of the compute.} Latent generators retrieve better at matched updates; native pixel generators close most of the gap, but only with far more training.
\end{findingbox}

\paragraph{Reconstruction rankings do not carry over to generation.}
The efficiency advantage makes RGB latent generation attractive, but leaves open which VAE to use. Reconstruction fidelity offers a ranking before generator training, yet the lowest-rFID VAE never produces the strongest siRNA retrieval at 100k updates in any of the 14 dataset--protocol settings (Appendix Tables~\ref{tab:compact_stage_readout_detail}--\ref{tab:compact_stage_readout_detail_impa}; Fig.~\ref{fig:generation-view}).
With the rendering fixed, every reconstruction score including the native readout ranks VAEs against generator retrieval on HUVEC512 in all five feature spaces, as reported for natural-image latent diffusion~\citep{yao2025reconstruction}, and on IMPA96 the relation is mostly positive but rarely significant (Appendix Table~\ref{tab:readout_generation_full}).
FLUX.1 leads reconstruction under most protocols on both datasets but produces the weakest latent generator under six of seven HUVEC512 protocols. SD3.5 provides the strongest retrieval under five IMPA96 protocols, so the generation ranking also changes with the data setting. The two 16-channel VAEs take every first place in reconstruction rFID, but neither latent width leads generation on both datasets.

\begin{findingbox}
\textbf{Reconstructs best, not necessarily generates best.} The best-reconstructing VAE does not yield the best-retrieving generator.
\end{findingbox}
\section{Limitations}
Our study covers seen siRNA perturbations in two six-channel RxRx1 settings, one with held-out batches, and the protocols as applied here rather than within their original pipelines. Five-channel assays such as JUMP \citep{chandrasekaran2023jump} and unseen perturbations remain to be tested. Our generators condition on perturbation identity and use one backbone family with one seed per configuration, and the two routes are compared as we implemented them (Appendix~\ref{app:generator-profiling}). Cell Painting-specific VAEs remain untested. The readout needs a paired native image, so it reaches generated images only through the rendering they are trained on. Scoring unpaired generated samples against the native stains would take the rendering out of generator evaluation and is left to future work. The reversal among released models holds on IMPA96 but not on BBBC021~\citep{bbbc021}, where retrieval by compound agrees with FD (Appendix Table~\ref{tab:bbbc021}).

\section{Conclusion}

We introduced CPGENeval to follow Cell Painting images from their stains to RGB, through VAE reconstruction, and into generative training. At every stage, the rendering determines what a pretrained VAE encodes, what a latent generator can produce, and what FID compares, yet the scores commonly used to choose it measure fidelity to the rendered images rather than to the cells.
A rendering that has already discarded cellular detail can still obtain low rFID, and the VAE that reconstructs best does not yield the generator that retrieves best.
Re-rendering the same generated samples changes gFID up to eightfold, and within one rendering, gFID can favor generators whose samples match their perturbations less well. On HUVEC512, renderings preferred by the native readout tend to train generators that retrieve better on held-out batches. Latent generation remains the faster route to strong retrieval, although longer pixel training narrows its lead substantially; the latent route also requires the rendering and the VAE to be fixed before training begins.

These results make rendering part of the experimental specification of Cell Painting generation. A rendering and its feature space should be reported with every FID and held fixed when generators are compared, and it should be checked against native targets on the data at hand before a generator is trained on it. VAEs and generators are better selected by condition-level measures, since fidelity scores can favor weaker candidates and evaluating only the selected model cannot reveal such a mismatch. The choice between the two routes then follows from whether the rendering is settled: with a validated rendering, RGB latent generation trains faster, and without one, native pixel generation leaves the rendering open. We release implementations of all seven protocols and the evaluation suite to make these checks routine.

\clearpage

\section*{Acknowledgments}
This work was supported by the Natural Sciences and Engineering Research Council of Canada (NSERC) through Discovery Grant RGPIN-2024-04048, awarded to Esma A\"{i}meur. We thank Calcul Qu\'ebec (\url{calculquebec.ca}), Compute Ontario (\url{computeontario.ca}) and the Digital Research Alliance of Canada (\url{alliancecan.ca}), formerly Compute Canada, which provide and manage the clusters used in this work.

\section*{AI use statement}
We used generative AI tools for four purposes.\\
(i)~\emph{Feedback on experimental design.} We used generative AI tools, including an LLM-based feedback tool made available through ICLR, to obtain comments on our research methodology and experimental design. We reviewed these comments; the experimental design is our own.\\
(ii)~\emph{Writing.} We used generative AI tools to draft and revise portions of the manuscript, including Appendix~\ref{app:datasets_and_prior_studies},~\ref{app:readout-image-size} and to check the text for readability.\\
(iii)~\emph{Literature search.} We used generative AI tools to identify related work missing from earlier drafts; we read each suggested paper before citing it.\\
(iv)~\emph{Code release.} We used Claude Code to prepare the released code for the camera-ready version. The authors wrote the main code framework; Claude Code helped organize the README and the license notices and trim scaffolding code.

We did not use generative AI tools to run experiments, analyze data, or produce results. The authors reviewed all AI-assisted text and suggestions and take responsibility for the final content of this work.

\section*{Ethics statement}

This work studies biological image generation through computational experiments on existing publicly available Cell Painting datasets, including RxRx1 HUVEC images and the U2OS crops released with \textit{IMPA}. Although these datasets contain images of human-derived cells, our study involves no new wet-lab experiments, biological sample collection, or studies involving human participants. We do not collect new personal or sensitive data or attempt to identify individuals. The datasets are used for research purposes in accordance with their applicable licenses and data-use conditions. Generated images are used for computational evaluation and visualization and should not be interpreted as new experimental observations or validated wet-lab biological evidence.

\newpage
\bibliography{iclr2027_conference}
\bibliographystyle{iclr2027_conference}
\newpage
\appendix
\makeatletter\setlength{\@fptop}{0pt}\setlength{\@fpsep}{14pt}\makeatother
The appendix follows the order of the main text: datasets and prior studies (Appendix~\ref{app:datasets_and_prior_studies}), rendering protocols (Appendix~\ref{appendix:detail}), VAE reconstruction (Appendix~\ref{app:vae-reconstruction}), the native readout and its additional analyses (Appendix~\ref{app:native-cp-readout}), generator training and evaluation (Appendix~\ref{app:generator-design}), and example images (Appendix~\ref{app:visualization}).

\section{Datasets and Additional Related Work}
\label{app:datasets_and_prior_studies}

\subsection{Datasets}

\begin{table}[hbt]
\centering
\caption{Datasets, image dimensions, and image counts.
Panel (a) reports source datasets and their published training and evaluation splits; panel (b) reports surveyed fluorescence image releases.
Counts are per image and include controls unless marked as treated.}
\label{tab:datasets}
\scriptsize
\setlength{\tabcolsep}{2.5pt}
\renewcommand{\arraystretch}{1.12}
\begin{tabular}{@{}>{\raggedright\arraybackslash}p{1.75in}clcrrr@{}}
\hline
\multicolumn{7}{@{}l}{\textbf{(a) Datasets used in this study}} \\[2pt]
\textbf{Dataset} & \textbf{Image size} & \textbf{Channel labels} & \textbf{Channels} & \textbf{Train} & \textbf{Eval} & \textbf{Batches} \\
\hline
RxRx1 \citep{rxrx1dataset} & $512\!\times\!512$ & DNA, ER, Actin, RNA, Mito, Golgi & 6 & 81{,}224 & 44{,}286 & 51 \\
\quad RxRx1 (HUVEC), treated & $512\!\times\!512$ & DNA, ER, Actin, RNA, Mito, Golgi & 6 & 35{,}376 & 17{,}692 & 24 \\
\quad RxRx1 (HEPG2), treated & $512\!\times\!512$ & DNA, ER, Actin, RNA, Mito, Golgi & 6 & 15{,}500 & 8{,}858 & 11 \\
\quad RxRx1 (RPE), treated & $512\!\times\!512$ & DNA, ER, Actin, RNA, Mito, Golgi & 6 & 15{,}506 & 8{,}834 & 11 \\
\quad RxRx1 (U2OS), treated & $512\!\times\!512$ & DNA, ER, Actin, RNA, Mito, Golgi & 6 & 6{,}648 & 4{,}410 & 5 \\
\hline
IMPA96 \citep{palma2025predicting} & $96\!\times\!96$ & DNA, ER, Actin, RNA, Mito, Golgi & 6 & 136{,}673 & 34{,}270 & 3 \\
\quad CellFlux eval. subset \citep{cellfluxV1} & $96\!\times\!96$ & DNA, ER, Actin, RNA, Mito, Golgi & 6 & 12{,}210 & 3{,}062 & 3 \\
\hline
\multicolumn{7}{@{}l}{\textbf{(b) Broader dataset survey}} \\[2pt]
\textbf{Dataset} & \textbf{Image size} & \textbf{Channel labels} & \textbf{Channels} & \multicolumn{2}{r}{\textbf{Total}} & \textbf{Batches} \\
\hline
BBBC021 \citep{bbbc021} & $1024\!\times\!1280$ & DNA, Tubulin, Actin & 3 & \multicolumn{2}{r}{13{,}200} & 10 \\
JUMP pilot / cpg0000 \citep{chandrasekaran2024three} & $1080\!\times\!1080$ & DNA, Mito, AGP, ER, RNA & 5 & \multicolumn{2}{r}{340{,}466} & 6 \\
Broad LINCS / cpg0004 \citep{broadlincs} & $2160\!\times\!2160$ & AGP, DNA, ER, Mito, RNA & 5 & \multicolumn{2}{r}{487{,}253} & 2 \\
Rohban / cpg0017 \citep{rohban2017systematic} & $1080\!\times\!1080$ & DNA, Mito, AGP, ER, RNA & 5 & \multicolumn{2}{r}{17{,}261} & 1 \\
RxRx3-core \citep{kraus2025rxrx3} & $512\!\times\!512$ & DNA, ER, Actin, RNA, Mito, Golgi & 6 & \multicolumn{2}{r}{222{,}601} & 180 \\
CDRP / Bray2017 \citep{bray2017dataset} & $520\!\times\!696$ & DNA, ER, RNA, AGP, Mito & 5 & \multicolumn{2}{r}{919{,}265$^{*}$} & -- \\
Golgi scattering \citep{lamiable2023revealing} & $128\!\times\!128$ & DNA, EGFP-CCR5 & 2 & \multicolumn{2}{r}{175{,}020$^{\dagger}$} & -- \\
Nuclear translocation \citep{lamiable2023revealing} & $256\!\times\!256$ & DNA, NF-$\kappa$B p65 & 2 & \multicolumn{2}{r}{15{,}999} & -- \\
LRRK2 \citep{lamiable2023revealing} & $256\!\times\!256$ & DNA, TH, $\alpha$-synuclein & 3 & \multicolumn{2}{r}{71{,}520} & -- \\
\hline
\end{tabular}
\end{table}

\paragraph{Experiments.} Our experiments use RxRx1 (HUVEC) $512\!\times\!512$ imaging sites and IMPA96, the $96\!\times\!96$ single-cell crops that IMPA released for the U2OS subset of RxRx1, both with six fluorescence channels.
IMPA96 crops are derived from RxRx1 U2OS batches 01--03. Train and Eval in Table~\ref{tab:datasets} follow the published training and test labels.
The IMPA split shares source batches, sites, and wells between training and evaluation; the original RxRx1 U2OS site split uses separate batches for training and testing.
The CellFlux eval. subset contains single-cell crops from 100 perturbations and does not represent its full training dataset.

\paragraph{Broader survey.} Panel (b) reports counts for the surveyed releases. RxRx3-core counts center crops per well; Golgi scattering, Nuclear translocation, and LRRK2 count prepared images in the released Phenexplain PNG archives. The remaining rows in panel (b) count imaging sites. The LINCS count covers 141 plates with publicly indexed image directories. $^{*}$CellCLIP reports 919,265 CDRP source images and a curated subset of about 284,000 images \citep{lu2026cellclip}. $^{\dagger}$The Golgi count covers only the released single-plate subset.
JUMP pilot / cpg0000 denotes CPJUMP1.

\paragraph{Clarifications.} Channel counts refer to fluorescence measurements before RGB rendering.
AGP denotes actin, Golgi, and plasma membrane; TH denotes tyrosine hydroxylase. Batches count acquisition groups: experiment IDs for RxRx1 and RxRx3-core, acquisition weeks for BBBC021, and metadata groups for cpg0000, cpg0004, and cpg0017. Repeated imaging sessions are counted separately. A dash denotes an unreported acquisition-batch count (CDRP: 406 plates).

\subsection{Scope of Prior Studies}
\label{app:evaluation_scope}
We survey eleven image-generation studies and two studies of reconstruction or representation learning.
Six generators operate directly on image pixels, and five operate in a latent space obtained by encoding the images.
GANs that use style codes but output pixels directly, such as \textit{Phenexplain} and \textit{IMPA}, are counted as pixel-space models; the latent-space group generates in an encoded image space.
Compressing Biology evaluates VAE reconstruction; CellCLIP learns image representations.
Table~\ref{tab:evaluation_scope_detail} lists each model family and the datasets covered by Table~\ref{tab:datasets}.
The RGB columns distinguish transforms used in training from those used to compute FID; display-only transforms are excluded.

\begin{table}[!htbp]
\centering
\providecommand{\ding}[1]{{\usefont{U}{pzd}{m}{n}\char#1\relax}}
\caption{RGB use in training and FID evaluation.}
\label{tab:evaluation_scope_detail}
\footnotesize
\setlength{\tabcolsep}{3pt}
\renewcommand{\arraystretch}{1.12}
\begin{tabular}{@{}>{\raggedright\arraybackslash}p{0.24\linewidth}>{\raggedright\arraybackslash}p{0.17\linewidth}>{\raggedright\arraybackslash}p{0.39\linewidth}*{2}{>{\centering\arraybackslash}p{\dimexpr0.10\linewidth-12pt\relax}}@{}}
\hline
\textbf{Study} & \textbf{Image model} & \textbf{Dataset} &
\multicolumn{2}{c@{}}{\textbf{RGB transform}} \\
\hline
& & & \textbf{Train} & \textbf{Eval} \\
\hline
\addlinespace[2pt]
\multicolumn{5}{@{}l}{\textit{(a) Pixel space}} \\
\hline
\addlinespace[2pt]
Phenexplain\newline\citep{lamiable2023revealing} & GAN & BBBC021; Golgi scattering; Nuclear translocation; LRRK2 & \ding{55} & \ding{55} \\
\addlinespace[2pt]
PhenDiff\newline\citep{bourou2024phendiff} & Diffusion & BBBC021; Golgi scattering & \ding{55} & \ding{55} \\
\addlinespace[2pt]
IMPA\newline\citep{palma2025predicting} & GAN & IMPA96; BBBC021; JUMP pilot / cpg0000 & \ding{55} & \ding{51} \\
\addlinespace[2pt]
CellFlux\newline\citep{cellfluxV1} & Flow matching & IMPA96; BBBC021; JUMP pilot / cpg0000 & \ding{55} & \ding{51} \\
\addlinespace[2pt]
CellFluxRL\newline\citep{wu2026cellfluxrl} & Flow matching & BBBC021 & \ding{55} & \ding{55} \\
\addlinespace[2pt]
MiT\newline\citep{mit} & Flow matching & IMPA96; BBBC021 & \ding{55} & \ding{51} \\
\addlinespace[2pt]
\hline
\addlinespace[2pt]
\multicolumn{5}{@{}l}{\textit{(b) Latent space}} \\
\hline
\addlinespace[2pt]
MorphoDiff\newline\citep{MorphoDiff} & Diffusion & RxRx1 (HUVEC); BBBC021; Rohban / cpg0017 & \ding{51} & \ding{51} \\
\addlinespace[2pt]
MorphDiff\newline\citep{wang2025prediction} & Diffusion & CDRP / Bray2017; Broad LINCS / cpg0004 & \ding{55} & \ding{51} \\
\addlinespace[2pt]
MorphGen\newline\citep{demirel2025morphgen} & Diffusion & RxRx1 (HUVEC, HEPG2, RPE, U2OS); Rohban / cpg0017 & \ding{55} & \ding{51} \\
\addlinespace[2pt]
CellFluxV2\newline\citep{zhang2026cellfluxv2} & Flow matching & IMPA96; BBBC021; JUMP pilot / cpg0000 & \ding{55} & \ding{55} \\
\addlinespace[2pt]
FreeBridge\newline\citep{wang2026freebridge} & Schr\"odinger bridge & RxRx1 (cell type not reported); BBBC021 & \ding{51} & \ding{55} \\
\addlinespace[2pt]
\hline
\addlinespace[2pt]
\multicolumn{5}{@{}l}{\textit{(c) Reconstruction and representation}} \\
\hline
\addlinespace[2pt]
Compressing Biology\newline\citep{cropsal2025compressing} & VAE & JUMP pilot / cpg0000 & \ding{55} & \ding{51} \\
\addlinespace[2pt]
CellCLIP\newline\citep{lu2026cellclip} & Contrastive learning & CDRP / Bray2017; RxRx3-core; JUMP pilot / cpg0000 & \ding{55} & \ding{55} \\
\addlinespace[2pt]
\hline
\addlinespace[2pt]
\textbf{CPGENeval (Ours)} & Flow matching & RxRx1 (HUVEC); IMPA96 & \ding{51} & \ding{51} \\
\addlinespace[2pt]
\hline
\end{tabular}
\par\vspace{4pt}
\begin{minipage}{\linewidth}
\footnotesize
Train covers training inputs, including encoding before latent-space training; Eval covers Inception-based FID evaluation.
\ding{51}: an explicit RGB conversion is reported in the paper or its released code for at least one listed dataset; \ding{55}: none is reported at that stage.
Selection and grouping count; native three-channel inputs and per-stain grayscale replication do not.
Compressing Biology has no training stage; CellCLIP reports no FID, and its reported pipeline encodes each stain as replicated grayscale, so the RGB export utility and the off-by-default RGB option in its released code are not counted.
FreeBridge's training mark follows its released BBBC021 pipeline; its RGB conversion for FID, and CellFluxV2's, are unspecified.
Dataset names and release scopes follow the dataset survey.
\end{minipage}
\end{table}

\clearpage
\section{Rendering Protocols}
\label{appendix:detail}

We apply seven source-derived rendering mappings to the same six-channel, 8-bit inputs: HUVEC512 sites and IMPA96 crops.
The stain order is $(1,\ldots,6)=(\mathrm{DNA},\mathrm{ER},\mathrm{Actin},\mathrm{RNA},\mathrm{Mito},\mathrm{Golgi})$.
For a pixel, $x=(x_1,\ldots,x_6)^\top$ denotes its stain intensities and $y=(y_R,y_G,y_B)^\top$ its rendered values.
Each mixing matrix below has one row per retained stain and one column per output channel.
Table~\ref{tab:rendering_recipes} summarizes the operations; the protocol descriptions give their original roles, numerical parameters, and adaptations to our inputs.

\begin{table}[!htbp]
\centering
\caption{Rendering operations used in the benchmark.
Stain numbers follow the six-channel order defined in the text; $Q_p$ denotes the $p$th percentile.
The BGR column indicates a final reversal from BGR to RGB.
The matrices and the exact order of clipping and quantization are specified below.}
\label{tab:rendering_recipes}
\begingroup
\footnotesize
\setlength{\tabcolsep}{2pt}
\renewcommand{\arraystretch}{1.2}
\begin{tabular}{@{}p{0.138\linewidth}p{0.081\linewidth}p{0.148\linewidth}p{0.090\linewidth}p{0.225\linewidth}p{0.190\linewidth}c@{}}
\hline
Protocol & Stains used & Pre-mix window & Mixing & Post-mix transform & Quantization & BGR \\
\hline
\textsc{Recursion} & 1--6 & Fixed $[0,h_k]$ & $C_{\mathrm R}$ & Clip sum to $[0,255]$ & Floor each stain contribution & No \\
\textsc{CellFlux} & 1--6 & $2x/255-1$ & $W_{\mathrm F}$ & Clip to $[-1,1]$; map to $[0,255]$ & Floor after mixing & No \\
\textsc{MorphGen} & 1--6 & None & $W_{\mathrm G}/3$ & Shared RGB $Q_{0.1}$--$Q_{99.9}$ stretch & Floor after stretch & No \\
\textsc{IMPA} & 1, 2, 3 & None & Stack & None & Preserve input bytes & No \\
\textsc{FreeBridge} & 1, 2, 4 & Per-stain $Q_1$--$Q_{99}$ & Stack & None & Nearest, ties up & No \\
\textsc{MorphDiff} & 1--5 & None & $C_{\mathrm D}$ & Per-output min--max; multiply by 256 & Nearest, ties to even; clip & Yes \\
\textsc{CellCLIP} & 1--5 & Fixed $[0,h_k]$ & $C_{\mathrm R,1:5}$ & Clip sum to $[0,255]$ & Floor each stain contribution & No \\
\hline
\end{tabular}
\endgroup
\end{table}

The mappings operate at the supplied spatial resolution and return 8-bit RGB images.
IMPA96 inputs already contain the preprocessing of the released crop dataset; rendering does not repeat that preprocessing.
Adaptive bounds are estimated separately for each supplied site or crop.
The recipe diagrams in Figures~\ref{fig:protocol-protocols-huvec-01}--\ref{fig:protocol-protocols-impa-02} show stain selection and relative mixing weights; the definitions below also specify gains, offsets, clipping, and quantization.

Near-white pixels have all three RGB values at least 250, and near-black pixels have all three values at most 5.
Table~\ref{tab:rendering_pixel_stats} reports image-wise mean fractions and sample standard deviations for each protocol over the full training sets, including controls: 39,342 HUVEC512 sites and 136,673 IMPA96 crops; a value of $0.00\%$ can reflect rounding.

\begin{table}[!t]
\centering
\caption{Near-white and near-black pixel fractions across rendering protocols. Values are image-wise means $\pm$ sample standard deviations (\%), over the full training sets including controls: 136,673 IMPA96 crops and 39,342 HUVEC512 sites. Near-white: all three RGB values $\geq 250$; near-black: all three $\leq 5$.}
\label{tab:rendering_pixel_stats}
\small
\setlength{\tabcolsep}{4pt}
\renewcommand{\arraystretch}{1.2}

\begin{tabular}{@{}lcccc@{}}
\hline
\textbf{Protocol}
& \multicolumn{2}{c}{\textbf{IMPA96}}
& \multicolumn{2}{c}{\textbf{HUVEC512}} \\
\cline{2-5}
& Near-white & Near-black
& Near-white & Near-black \\
\hline
\textsc{MorphGen}
& $0.06 \pm 0.24$
& $1.64 \pm 6.71$
& $0.00 \pm 0.01$
& $1.69 \pm 7.08$ \\

\textsc{CellFlux}
& $0.10 \pm 0.43$
& $22.38 \pm 23.64$
& $0.00 \pm 0.00$
& $99.63 \pm 0.60$ \\

\textsc{Recursion}
& $63.68 \pm 25.55$
& $1.32 \pm 6.04$
& $0.13 \pm 0.19$
& $0.00 \pm 0.09$ \\

\textsc{IMPA}
& $0.00 \pm 0.00$
& $3.80 \pm 10.89$
& $0.00 \pm 0.00$
& $12.48 \pm 19.34$ \\

\textsc{FreeBridge}
& $0.17 \pm 0.27$
& $8.19 \pm 13.59$
& $0.13 \pm 0.11$
& $8.17 \pm 10.47$ \\

\textsc{MorphDiff}
& $0.00 \pm 0.01$
& $4.07 \pm 11.08$
& $0.00 \pm 0.00$
& $12.52 \pm 17.14$ \\

\textsc{CellCLIP}
& $54.92 \pm 30.07$
& $3.45 \pm 10.44$
& $0.07 \pm 0.13$
& $0.16 \pm 2.23$ \\
\hline
\end{tabular}
\end{table}

\paragraph{\textsc{Recursion}.}
\emph{Source.} The RxRx1 visualization utility,\footnote{\href{https://github.com/recursionpharma/rxrx1-utils/blob/31e6f9b826c6de84f531cd2b4f67bfc158036d7d/rxrx/io.py}{\texttt{rxrx1-utils/rxrx/io.py}}, commit \texttt{31e6f9b}.}
also adopted by \textit{MorphoDiff}~\citep{MorphoDiff} to prepare RGB images for training and FID evaluation.
\emph{Original input.} Raw six-channel RxRx1 sites.
\emph{Selection.} All six stains.
\emph{Calibration.} Fixed per-stain upper bounds $h=(51,107,64,191,89,191)$ give $\bar{x}_k=\min(x_k/h_k,1)$.
\emph{Mixing.} Each calibrated stain contributes one row of the integer color table
\begin{equation}
C_{\mathrm R}=\begin{bmatrix}
19&0&249\\
42&255&31\\
255&0&25\\
45&255&252\\
250&0&253\\
254&255&40
\end{bmatrix}.
\label{eq:recipe_recursion_palette}
\end{equation}
\emph{Post-processing.} Truncate each nonnegative stain contribution before accumulation, then clip the sum:
\begin{equation}
y_j=\operatorname{clip}_{[0,255]}\!\left(\sum_{k=1}^{6}\left\lfloor\bar{x}_k C_{\mathrm R,kj}\right\rfloor\right),
\qquad j\in\{R,G,B\}.
\label{eq:recipe_recursion_output}
\end{equation}
The output is stored as uint8 RGB without channel reversal; clipping and quantization make the complete map nonlinear.
\emph{Six-channel adaptation.} Stain order, bounds, and colors are retained. We replace the source's fixed $512\times512$ reshape with the supplied image dimensions, allowing the same pixelwise map to process IMPA96 crops.
\emph{Under transfer.} The fixed bounds and clipped sum saturate bright inputs in the preprocessed crop domain.

\paragraph{\textsc{CellFlux}.}
\emph{Source.} The six-to-three-channel converter used for FID evaluation in \textit{CellFlux}~\citep{cellfluxV1}.\footnote{\href{https://github.com/yuhui-zh15/CellFlux/blob/041c4c071056896316338872145cef164b07a5fc/training/data_utils.py}{\texttt{CellFlux/training/data\_utils.py}} and \href{https://github.com/yuhui-zh15/CellFlux/blob/041c4c071056896316338872145cef164b07a5fc/eval_fid.py}{\texttt{eval\_fid.py}}, commit \texttt{041c4c0}.}
\emph{Original input.} IMPA-preprocessed six-channel RxRx1 U2OS crops, normalized to the model's $[-1,1]$ intensity convention before RGB conversion.
\emph{Selection.} All six stains.
\emph{Calibration.} The fixed affine transform is $u=2x/255-\mathbf{1}$, without image-dependent bounds.
\emph{Mixing.} Apply $m=W_{\mathrm F}^{\top}u$, with
\begin{equation}
W_{\mathrm F}=\begin{bmatrix}
0&0&1\\
0&1&0\\
1&0&0\\
0&0.5&0.5\\
0.5&0&0.5\\
0.5&0.5&0
\end{bmatrix}.
\label{eq:recipe_cellflux_matrix}
\end{equation}
\emph{Post-processing.} Clip each mixed channel to $[-1,1]$, map it to $[0,255]$, and take the floor:
\begin{equation}
y=\left\lfloor255\left(\tfrac12\operatorname{clip}_{[-1,1]}(m)+\tfrac12\right)\right\rfloor.
\label{eq:recipe_cellflux_output}
\end{equation}
The output is uint8 RGB without channel reversal.
Each output column of $W_{\mathrm F}$ sums to 2.
Ignoring floating-point rounding, the same expression is $y_j=\lfloor\operatorname{clip}_{[0,255]}(\sum_k W_{\mathrm F,kj}x_k-127.5)\rfloor$; weighted sums at or below 127.5 therefore map to zero.
\emph{Six-channel adaptation.} We retain the six-channel order and fixed affine transform, and omit the source loader's stochastic $U[0,1)$ dequantization noise to obtain a deterministic mapping of the supplied bytes.
\emph{Under transfer.} The fixed offset suppresses low raw intensities, explaining the large near-black regions under transfer to HUVEC512.

\paragraph{\textsc{MorphGen}.}
\emph{Source.} The RGB conversion used for visualization and FID evaluation in \textit{MorphGen}~\citep{demirel2025morphgen}.\footnote{\href{https://github.com/czi-ai/MorphGen/blob/cc8ee42c12a195d947ef3ab4fbf9aee5b87a3ed7/sc_perturb/dataset.py}{\texttt{MorphGen/sc\_perturb/dataset.py}}, functions \texttt{to\_rgb} and \texttt{rescale\_intensity}, commit \texttt{cc8ee42}.}
\emph{Original input.} Multichannel Cell Painting images, including six-channel RxRx1 sites; the evaluation code invokes the converter separately for each image.
\emph{Selection.} All six stains.
\emph{Calibration.} Estimate one shared 0.1st--99.9th percentile window from the three mixed output channels of each image.
\emph{Mixing.} Compute $m=W_{\mathrm G}^{\top}x/3$ using
\begin{equation}
W_{\mathrm G}=\begin{bmatrix}
0&0&1\\
0&1&0\\
1&0&0\\
0&1&1\\
1&0&1\\
1&1&0
\end{bmatrix}.
\label{eq:recipe_morphgen_matrix}
\end{equation}
\emph{Post-processing.} Set $a=m/255$, flatten the full mixed image in channel--height--width order, and sample every 100th value starting at index zero.
Let $\ell$ and $h$ be the 0.001 and 0.999 quantiles of that sample.
For $h>\ell$, return
\begin{equation}
y=\left\lfloor255\,\frac{\operatorname{clip}_{[\ell,h]}(a)-\ell}{h-\ell}\right\rfloor
\label{eq:recipe_morphgen_output}
\end{equation}
as uint8 RGB without channel reversal.
Thus the window is shared across mixed RGB channels, whereas \textsc{FreeBridge} stretches selected input stains independently before stacking.
\emph{Six-channel adaptation.} We retain all six channel positions and estimate bounds on the supplied site or crop.

\paragraph{\textsc{IMPA}.}
\emph{Source.} The default three-channel selection in the FID evaluation of \textit{IMPA}~\citep{palma2025predicting}.\footnote{\href{https://github.com/theislab/IMPA/blob/13eb82f582268b43ffe5173e75c3ba8b3f42c8d8/IMPA/eval/eval.py}{\texttt{IMPA/eval/eval.py}} and \href{https://github.com/theislab/IMPA/blob/13eb82f582268b43ffe5173e75c3ba8b3f42c8d8/IMPA/eval/gan_metrics/fid.py}{\texttt{gan\_metrics/fid.py}}, commit \texttt{13eb82f}.}
\emph{Original input.} IMPA-preprocessed U2OS $96\times96$ crops, read as normalized six-channel floating-point images for evaluation.
\emph{Selection.} Stains 1, 2, and 3: DNA, ER, and Actin.
\emph{Calibration.} No additional intensity calibration at the RGB mapping stage.
\emph{Mixing.} Stack the selected planes directly as $y=(x_1,x_2,x_3)^\top$.
\emph{Post-processing.} Preserve the input uint8 values, with DNA mapped to red, ER to green, and Actin to blue; there is no clipping, requantization, or channel reversal.
\emph{Six-channel adaptation.} We retain the source's default channel indices on both datasets and omit RNA, Mito, and Golgi. The benchmark preserves the selected bytes and omits the source loader's stochastic dequantization; the source FID path consumes normalized floats.

\paragraph{\textsc{FreeBridge}.}
\emph{Source.} The image-preparation script released with \textit{FreeBridge}~\citep{wang2026freebridge}, which produces RGB single-cell crops for its model pipeline.\footnote{\href{https://github.com/Y-Research-SBU/FreeBridge/blob/f285a22b3f5dc2edbc6a6b3f3f073f16e7e083f4/data_prep/crop_bbbc021_singlecell.py}{\texttt{FreeBridge/data\_prep/crop\_bbbc021\_singlecell.py}}, commit \texttt{f285a22}.}
\emph{Original input.} Full-field channel TIFFs in the released BBBC021 preparation script; it rescales each selected plane before extracting $96\times96$ crops.
\emph{Selection.} The source chooses the first available triple from the one-based priority list $(1,2,4)$, $(1,2,3)$, $(2,3,4)$, $(1,3,4)$. On our six-channel inputs, this selects DNA, ER, and RNA.
\emph{Calibration.} For each selected stain $k$, estimate $\ell_k=Q_1(x_k)$ and $h_k=Q_{99}(x_k)$ from all pixels of the supplied image and set $z_k=\operatorname{clip}_{[0,1]}((x_k-\ell_k)/(h_k-\ell_k))$. If $h_k\leq\ell_k+10^{-6}$, return a zero plane.
\emph{Mixing.} Stack the three independently calibrated planes in the order $(1,2,4)$, without cross-stain mixing.
\emph{Post-processing.} Quantize each plane as $\lfloor255z_k+0.5\rfloor$ and store uint8 RGB, giving nearest rounding with ties upward and no channel reversal.
\emph{Six-channel adaptation.} The stain selection follows the source's default priority without an override. Bounds are estimated over each HUVEC512 site or each already-preprocessed IMPA96 crop; the latter changes the support of the percentiles relative to stretching a full field before cropping. We retain the supplied spatial extent.

\paragraph{\textsc{MorphDiff}.}
\emph{Source.} The \texttt{composite} function in \textit{MorphDiff}~\citep{wang2025prediction}, which writes three-channel PNG files after the five-channel images are generated and saved; the paper converts five-channel outputs to RGB to compute its generative metrics, including FID.\footnote{\href{https://github.com/biomap-research/MorphDiff/blob/80f79ca30a269599b7b10caa0c86fa9739496b0e/scripts/gene_img2img_5c.py}{\texttt{MorphDiff/scripts/gene\_img2img\_5c.py}}, active \texttt{drug} palette, commit \texttt{80f79ca}.}
\emph{Original input.} Five planes labeled in the source as \texttt{ERSyto}, \texttt{ERSytoBleed}, \texttt{Hoechst}, \texttt{Mito}, and \texttt{Ph\_golgi}, in that order.
\emph{Selection.} Our implementation supplies the first five RxRx1 stains: DNA, ER, Actin, RNA, and Mito.
\emph{Calibration.} There is no pre-mix intensity calibration. Each mixed output plane is subsequently scaled using its own spatial minimum and maximum.
\emph{Mixing.} Compute $m=C_{\mathrm D}^{\top}x_{1:5}$ with the source's active palette,
\begin{equation}
C_{\mathrm D}=\begin{bmatrix}
1&0&0\\
0&1&0\\
0&0&1\\
0&0.4&0.4\\
0.4&0.2&0.2
\end{bmatrix}.
\label{eq:recipe_morphdiff_palette}
\end{equation}
Its columns denote the working BGR planes used by the source's OpenCV image writer.
The paper reports weights of 0.5 for the fourth and fifth planes; we follow the released code.
\emph{Post-processing.} For each working plane $j$, compute spatial extrema $\ell_j=\min m_j$ and $h_j=\max m_j$ and, for $h_j>\ell_j$, set $v_j=256(m_j-\ell_j)/(h_j-\ell_j)$.
Round to the nearest integer (ties to even), clip to $[0,255]$, cast to uint8, and reverse BGR to RGB.
The scale is 256, including clipping of the upper endpoint.
Independent output scaling can change relative channel intensities and therefore color ratios between images.
\emph{Six-channel adaptation.} The five inputs are assigned by position, not matched to the source's stain names; the separate RxRx1 Golgi plane is omitted rather than combined with another stain. The recipe diagrams show the effective RGB coefficients after the final channel reversal.
Because the source planes combine stains differently from RxRx1 (e.g., \texttt{Ph\_golgi} combines actin, Golgi, and plasma membrane), no complete one-to-one semantic assignment exists; \textsc{MorphDiff} here therefore tests the source palette and its per-plane min--max stretch rather than its intended stain colors.

\paragraph{\textsc{CellCLIP}.}
\emph{Source.} The RGB export utility released with the \textit{CellCLIP} representation-learning codebase~\citep{lu2026cellclip}.\footnote{\href{https://github.com/suinleelab/CellCLIP/blob/95d909b4c090cb6de2c45cfd60f9b194e70812ef/preprocessing/convert_rgb.py}{\texttt{CellCLIP/preprocessing/convert\_rgb.py}}, commit \texttt{95d909b}.}
\emph{Original input.} Preprocessed Cell Painting arrays; the released RxRx3-core example selects and reorders five planes before RGB export.
\emph{Selection.} DNA, ER, Actin, RNA, and Mito; Golgi is omitted.
\emph{Calibration.} Use the first five \textsc{Recursion} bounds, $h_{1:5}=(51,107,64,191,89)$, with $\bar{x}_k=\min(x_k/h_k,1)$.
\emph{Mixing.} Use the first five rows of $C_{\mathrm R}$ in Eq.~\ref{eq:recipe_recursion_palette}.
\emph{Post-processing.} Truncate each stain contribution before summation and clip to $[0,255]$, as in Eq.~\ref{eq:recipe_recursion_output} with $k=1,\ldots,5$. Store uint8 RGB without channel reversal.
\emph{Six-channel adaptation.} Accounting for the source's one-based input permutation $(2,4,5,1,3)$ and correspondingly ordered color table gives the same map as \textsc{Recursion} restricted to stains 1--5. We apply this RGB stage to the supplied bytes; the source's earlier dataset preprocessing is outside this mapping.

\section{VAE Reconstruction Details}
\label{app:vae-reconstruction}

We evaluate five frozen RGB VAEs (SD1.4, SD ft-MSE, SDXL, SD3.5, and FLUX.1) under seven rendering protocols using 39,342 $512\times512$ RxRx1 (HUVEC) sites and 136,673 $96\times96$ IMPA96 crops from their training splits, including treatment and control images.
All protocol--VAE combinations use the same images within each dataset.
Rendered RGB inputs are mapped from $[0,255]$ to $[-1,1]$, encoded using the posterior mode, and decoded directly without resizing.
Decoded values are clipped to $[-1,1]$, mapped back to $[0,255]$, and rounded to 8-bit RGB without further contrast normalization.
We report mean per-image PSNR, RGB SSIM and LPIPS against the corresponding rendered inputs (Tables~\ref{tab:compact_stage_readout_detail} and~\ref{tab:compact_stage_readout_detail_impa}).
Pooled rFID compares the full rendered and reconstructed image sets using 2,048-dimensional Inception-v3 features.

\section{Native Readout}
\label{app:native-cp-readout}

\subsection{Targets and Readers}

\paragraph{Native CellProfiler targets.}
We compute CellProfiler measurements once from the six native stains.
Otsu segmentation of the DNA channel defines nuclei, followed by an eight-pixel nearest-nucleus expansion; objects whose expanded region touches the image boundary are excluded.
These are fixed nuclear neighborhoods, not whole-cell segmentations.
Each stain supplies intensity fractions in four scaled radial bins, giving $6\times4=24$ targets per object.
The full readout adds 12 intensity, 24 texture and 48 granularity targets from the same objects, 108 in total. Pooled weights the four families equally over the native-supported targets, those that the native reader predicts reliably. We chose these targets on a random subset of the images used for the readout (512 HUVEC512 sites and 996 IMPA96 crops), using only the native reader, before running the full evaluation. A target is kept if the 95\% lower bound of its held-out $R^2$ is above zero, both overall and against the within-batch reference, and its $R^2$ is positive in at least 75\% of held-out batches. This must hold at all four grid sizes ($6\times6$, $8\times8$, $10\times10$ and $12\times12$). The rule keeps 98 targets on HUVEC512 and 63 on IMPA96. The family columns use all targets of a family and Pooled uses only the kept ones (12, 24, 18 and 44 on HUVEC512; 12, 20, 15 and 16 on IMPA96, for intensity, radial, texture and granularity), so Pooled differs from the mean of the four columns and is not comparable across the two datasets.
Zero total native intensity or a nonfinite radial fraction invalidates that target measurement; all representations share these target-specific exclusions.
We do not measure CellProfiler features on RGB or reconstructed RGB images.

\paragraph{Spatial inputs and frozen readers.}
At each native nuclear centroid, we extract the same $64\times64$ window from every representation, using reflection padding at image boundaries.
Channel-wise means and population standard deviations on an $8\times8$ grid give 384 RGB features or 768 native six-channel features, with intensities scaled to $[0,1]$.
A reader fitted on the native features gives a reference value for the readout.
For each rendering protocol, a ridge reader predicts the fixed native targets from real RGB features; its coefficients and standardization remain frozen when applied to the five corresponding VAE reconstructions.
These scores measure predictability under the specified reader, not irreversible information loss or an information bound.

\subsection{Batch Separation and Statistical Analysis}
\label{app:cp-statistical-analysis}

\paragraph{Batch separation and model selection.}
We use leave-one-experimental-batch-out evaluation, with 16 outer folds for HUVEC512 and three for IMPA96.
Each held-out batch includes all of its plates, wells, sites or crops, and objects; all protocols and VAEs use the same split assignments.
Within the remaining batches, regularization is selected using three inner batch-grouped folds for HUVEC512 and two for IMPA96.
Separately for each input representation, outer fold, and target family, we select one $\lambda\in\{10^{-4},10^{-3},\ldots,10^{2}\}$ by the mean target-wise inner out-of-fold $R^2$ and refit on all outer-training batches.
Feature centering, scaling, and ridge fitting use only the relevant training fold, with equal well weighting and an unpenalized intercept.
VAE reconstructions never enter fitting or hyperparameter selection.

\paragraph{Equal well weighting.}
For target $f$, let $\mathcal{W}_f$ contain wells with at least one valid native measurement, and let $I_{wf}$ be the valid objects in well $w$, with $n_{wf}=|I_{wf}|$.
For any object-level quantity $u$, define the equal-well average
\begin{equation}
\langle u\rangle_f
=\frac{1}{|\mathcal{W}_f|}\sum_{w\in\mathcal{W}_f}
\frac{1}{n_{wf}}\sum_{i\in I_{wf}}u_i.
\label{eq:cp-equal-well}
\end{equation}
The same inverse-object-count weighting is used in ridge fitting.
After combining the outer-fold predictions, representation $s$ receives the score
\begin{equation}
R_{f,s}^{2}
=1-\frac{\langle(\hat t_{f,s}-t_f)^2\rangle_f}
{\langle(t_f-\langle t_f\rangle_f)^2\rangle_f}.
\label{eq:cp-weighted-r2}
\end{equation}
Thus, errors are computed for individual objects before averaging within wells, and the numerator and target variance use identical weights.
We do not average well-wise or fold-wise $R^2$ values.
Negative scores are retained; a numerically zero target-variance denominator is recorded as undefined rather than replaced by zero.

\paragraph{Within-batch controls.}
Table~\ref{tab:cp-batch-controls} gives the overall radial scores and two pooled within-batch summaries for the native and real RGB inputs.
The first retains the squared prediction errors in Eq.~\ref{eq:cp-weighted-r2} but replaces the global target mean in its denominator with the corresponding batch's equal-well target mean.
The second also centers predictions and targets separately within each batch before computing the numerator.
The first uses within-batch target variation as its reference; the second removes batch-specific mean prediction errors as well.
Both are descriptive evaluations of the existing out-of-fold predictions and do not refit the reader or change the primary score.
On IMPA96, batch centering raises the \textsc{Recursion} RGB score from 0.041 to 0.243, still below half the centered native score of 0.578.
With within-batch target variation as the reference, its score before centering is $-0.029$, showing that batch-specific mean prediction errors contribute to the deficit.
Differential saturation under fixed gains is a possible mechanism, but these controls do not isolate its contribution.

\begin{table}[!htb]
\centering
\small
\setlength{\tabcolsep}{5pt}
\renewcommand{\arraystretch}{1.05}
\caption{Radial readout under batch holdout. Overall values are means of 24 target-wise $R^2$ scores with paired hierarchical 95\% confidence intervals. The within-batch reference changes the target-variance denominator; batch centering additionally removes batch-specific mean prediction errors.}
\label{tab:cp-batch-controls}
\begin{tabular*}{\linewidth}{@{\extracolsep{\fill}}lccc@{}}
\hline
Input & Overall $R^2$ [95\% CI] & Within-batch reference & Batch-centered \\
\hline
\multicolumn{4}{@{}l}{\textbf{HUVEC512}} \\
\hline
Native six-channel & 0.658 [0.637, 0.670] & 0.618 & 0.640 \\
\textsc{MorphGen} & 0.621 [0.604, 0.630] & 0.573 & 0.606 \\
\textsc{CellFlux} & 0.182 [0.147, 0.202] & 0.060 & 0.208 \\
\textsc{Recursion} & 0.652 [0.630, 0.664] & 0.612 & 0.644 \\
\textsc{IMPA} & 0.606 [0.578, 0.621] & 0.553 & 0.599 \\
\textsc{FreeBridge} & 0.549 [0.525, 0.559] & 0.466 & 0.602 \\
\textsc{MorphDiff} & 0.584 [0.569, 0.590] & 0.523 & 0.582 \\
\textsc{CellCLIP} & 0.646 [0.622, 0.660] & 0.601 & 0.644 \\
\hline
\multicolumn{4}{@{}l}{\textbf{IMPA96}} \\
\hline
Native six-channel & 0.552 [0.434, 0.631] & 0.520 & 0.578 \\
\textsc{MorphGen} & 0.496 [0.385, 0.559] & 0.460 & 0.529 \\
\textsc{CellFlux} & 0.441 [0.273, 0.535] & 0.406 & 0.464 \\
\textsc{Recursion} & 0.041 [$-$0.198, 0.133] & $-$0.029 & 0.243 \\
\textsc{IMPA} & 0.558 [0.455, 0.609] & 0.530 & 0.571 \\
\textsc{FreeBridge} & 0.512 [0.408, 0.558] & 0.480 & 0.538 \\
\textsc{MorphDiff} & 0.524 [0.417, 0.573] & 0.493 & 0.542 \\
\textsc{CellCLIP} & 0.149 [$-$0.057, 0.342] & 0.088 & 0.305 \\
\hline
\end{tabular*}
\end{table}

\paragraph{Target aggregation and paired changes.}
Our primary summary is the arithmetic mean of the 24 radial target-wise $R^2$ values, equivalently averaging the four bins within each stain and then the six stains with equal weight.
The four intensity fractions sum to one and are not treated as independent observations for uncertainty estimation.
Table~\ref{tab:cp-impa-stains} gives the six stain-wise radial means for native inputs and the \textsc{IMPA} RGB protocol.
Undefined target-wise scores are excluded from the corresponding mean.
For each protocol and VAE, the paired change is $\Delta R^2=R^2_{\mathrm{rec}}-R^2_{\mathrm{RGB}}$, using the same objects, native targets, folds, and frozen reader.
Negative values indicate lower readout performance after VAE reconstruction.

\begin{table}[!htbp]
\centering
\small
\setlength{\tabcolsep}{4pt}
\renewcommand{\arraystretch}{1.05}
\caption{Per-stain radial $R^2$, averaging the four bins within each stain. The \textsc{IMPA} rendering retains DNA, ER, and Actin; RNA, Mito, and Golgi do not enter its RGB channels. These are point estimates under the same batch holdout as the primary scores.}
\label{tab:cp-impa-stains}
\begin{tabular*}{\linewidth}{@{\extracolsep{\fill}}llrrrrrr@{}}
\hline
Dataset & Input & DNA & ER & Actin & RNA & Mito & Golgi \\
\hline
HUVEC512 & Native & 0.644 & 0.717 & 0.614 & 0.704 & 0.620 & 0.650 \\
HUVEC512 & \textsc{IMPA} RGB & 0.630 & 0.697 & 0.584 & 0.660 & 0.553 & 0.512 \\
\hline
IMPA96 & Native & 0.607 & 0.652 & 0.588 & 0.662 & 0.218 & 0.585 \\
IMPA96 & \textsc{IMPA} RGB & 0.574 & 0.653 & 0.609 & 0.643 & 0.330 & 0.539 \\
\hline
\end{tabular*}
\end{table}

\paragraph{Hierarchical paired confidence intervals.}
We compute 95\% percentile intervals from 1,000 hierarchical bootstrap replicates.
Each replicate samples experimental batches with replacement, then plates within each selected batch, and wells within each selected plate, preserving the observed number of units at each level.
All objects in a selected well remain together, and the same resampling weights are shared across targets, RGB inputs, and VAE reconstructions.
For each replicate, we recompute the weighted target variance and $R^2$, then form target-family means and paired differences before taking the 2.5th and 97.5th percentiles.
Mean and difference intervals are computed jointly, not from marginal confidence bounds.
Readers, hyperparameters, masks, and target lists remain fixed throughout resampling, so the intervals exclude uncertainty from refitting or feature selection; they are pointwise and unadjusted for multiplicity.
IMPA96 has only three experimental batches, so its intervals are exploratory.

\subsection{Readers}
\label{app:readers}
We replace the ridge reader with an MLP and with kernel ridge on random Fourier features, evaluated on the same held-out batches and frozen in the same way (Table~\ref{tab:readers}). Under all three readers, saturated renderings rank last on the radial targets, and the highest-ranked rendering is a protocol published for the dataset except under the MLP on HUVEC512, where \textsc{IMPA} is 0.007 ahead of \textsc{Recursion}. We compare the sign of each fidelity metric's agreement with the readout over 80 cells: 2 datasets $\times$ 4 metrics $\times$ 5 target sets (the four families and Pooled) $\times$ 2 selections (rendering and VAE), of which Table~\ref{tab:compact_stage_readout} prints 48. The sign is unchanged in all 53 cells where it is significant under ridge, and in 76 and 78 of all 80 cells for the MLP and RFF.

\begin{table}[!htb]
\centering
\definecolor{TauNeg}{HTML}{C8473F}
\caption{Saturated renderings rank last on the radial targets under every reader, and an MLP and RFF (kernel ridge on random Fourier features) read more than ridge from the native channels and from every non-saturated rendering. $R^2_{\mathrm{RGB,radial}}$ of each input under each reader; red: saturated rendering; bold: best rendering by unrounded value.}
\label{tab:readers}
\footnotesize\setlength{\tabcolsep}{4pt}
\begin{tabular*}{\linewidth}{@{\extracolsep{\fill}}lccc|ccc@{}}
\hline
& \multicolumn{3}{c|}{\textbf{HUVEC512}} & \multicolumn{3}{c}{\textbf{IMPA96}} \\
{\textbf{Input}} & {Ridge} & {MLP} & {RFF} & {Ridge} & {MLP} & {RFF} \\
\hline
Native & 0.66 & 0.87 & 0.70 & 0.55 & 0.72 & 0.56 \\
\hline
\textsc{MorphGen} & 0.62 & 0.82 & 0.64 & 0.50 & 0.64 & 0.53 \\
\textsc{CellFlux} & \textcolor{TauNeg}{0.18} & \textcolor{TauNeg}{0.25} & \textcolor{TauNeg}{0.12} & 0.44 & 0.63 & 0.51 \\
\textsc{Recursion} & \textbf{0.65} & 0.84 & \textbf{0.69} & \textcolor{TauNeg}{0.04} & \textcolor{TauNeg}{$-$0.06} & \textcolor{TauNeg}{$-$0.01} \\
\textsc{IMPA} & 0.61 & \textbf{0.84} & 0.68 & \textbf{0.56} & \textbf{0.73} & \textbf{0.57} \\
\textsc{FreeBridge} & 0.55 & 0.69 & 0.60 & 0.51 & 0.68 & 0.56 \\
\textsc{MorphDiff} & 0.58 & 0.82 & 0.64 & 0.52 & 0.71 & 0.56 \\
\textsc{CellCLIP} & 0.65 & 0.83 & 0.68 & \textcolor{TauNeg}{0.15} & \textcolor{TauNeg}{0.28} & \textcolor{TauNeg}{$-$0.05} \\
\hline
\end{tabular*}
\end{table}

\subsection{Spatial Arrangement}
\label{app:spatial}
To test whether the readers use the arrangement of the cell rather than its pixel values alone, we cut each $64\times64$ object window into 64 blocks of $8\times8$ pixels and permute their positions, identically across channels and inputs, so the pixels of every window are unchanged. The frozen readers lose most of their accuracy on native and non-saturated inputs, most on the radial targets (Table~\ref{tab:spatial}).

\begin{table}[!htbp]
\centering
\definecolor{TauNeg}{HTML}{C8473F}
\caption{Permuting the 64 blocks of $8\times8$ pixels in each object window, which keeps every pixel, lowers $R^2$ for native and non-saturated inputs in every family, most on the radial targets. $\Delta R^2$: permuted minus intact, as [min, max] over renderings, not an interval estimate; every native and non-saturated paired 95\% interval excludes zero; readers frozen; red: saturated renderings. Pooled as in Table~\ref{tab:compact_stage_readout}.}
\label{tab:spatial}
\footnotesize\setlength{\tabcolsep}{3pt}
\begin{tabular*}{\linewidth}{@{\extracolsep{\fill}}l|ccccc@{}}
\hline
{\textbf{Input}} & {\textbf{Intensity}} & {\textbf{Radial}} & {\textbf{Texture}} & {\textbf{Granularity}} & {\textbf{Pooled}} \\
\hline
\textit{HUVEC512} & & & & & \\
Native & $-$0.90 & $-$1.71 & $-$0.64 & $-$0.25 & $-$0.90 \\
Non-saturated (6) & [$-$1.15, $-$0.40] & [$-$2.06, $-$1.19] & [$-$0.75, $-$0.32] & [$-$0.39, $-$0.23] & [$-$1.02, $-$0.58] \\
\textcolor{TauNeg}{Saturated (1)} & $-$0.14 & $-$0.23 & $-$0.17 & $-$0.06 & $-$0.16 \\
\hline
\textit{IMPA96} & & & & & \\
Native & $-$1.01 & $-$1.24 & $-$0.50 & $-$0.38 & $-$0.87 \\
Non-saturated (5) & [$-$1.36, $-$0.56] & [$-$1.66, $-$0.78] & [$-$0.78, $-$0.51] & [$-$0.41, $-$0.22] & [$-$1.11, $-$0.58] \\
\textcolor{TauNeg}{Saturated (2)} & [$-$0.81, $-$0.73] & [$-$0.34, $-$0.13] & [$-$0.86, $-$0.54] & [$-$6.21, $-$4.31] & [$-$1.14, $-$1.08] \\
\hline
\end{tabular*}
\end{table}

\subsection{Image Size}
\label{app:readout-image-size}
Table~\ref{tab:readout_down} repeats the selection analysis of Section~\ref{sec:low_rfid_cell_features} on HUVEC512 tiles and block means. All sizes use the same 747,406 objects in 19,616 wells of all 16 batches, those whose 64-pixel window lies inside one 128-pixel tile. The 39,272 readout sites give 157,088 and 628,352 tiles, and every fidelity metric is computed over all images of a size.

\paragraph{Block means.} Tiles keep the pixel scale and shrink the field of view. To change the resolution itself, we also average $2\times2$ and $4\times4$ blocks of each native site before rendering, keep the same objects and targets, and shrink the readout window to the same physical size (32 and 16 pixels). The RGB readout barely changes across sizes (Table~\ref{tab:readout_down}; Fig.~\ref{fig:readout_down}), so the rendering retains the same signal at every size. The reconstructions lose more signal as cells shrink, and the VAEs differ: at block mean 128 under \textsc{Recursion}, the three four-channel VAEs lose all of the radial signal, and the 16-channel SD3.5 and FLUX.1 retain part of it. Fidelity metrics still choose saturated renderings, and PSNR, SSIM and LPIPS still rank VAEs in the direction of the readout. Because the VAEs differ, comparing renderings after reconstruction becomes unreliable at block mean 128, where the readout chooses \textsc{CellFlux} for one VAE; we therefore evaluate the rendering on RGB first.

\begin{table}[!htbp]
\centering
\caption{Image size does not change how the native readout ranks renderings: at all five HUVEC512 sizes, $R^2_{\mathrm{RGB,radial}}$ ranks \textsc{Recursion} first and the saturated \textsc{CellFlux} (red) last, while PSNR, SSIM and LPIPS choose \textsc{CellFlux} for at least 4 of 5 VAEs. Block means remove radial signal from reconstructions, most at block mean 128. Ref.: $R^2_{\mathrm{RGB,radial}}$; Recon.: $R^2_{\mathrm{rec,radial}}$, mean [min, max] over 5 VAEs; saturated choices: VAEs of 5 (readout by Recon.); $\bar\tau_b$: range over PSNR, SSIM, LPIPS with Recon.}
\label{tab:readout_down}
\definecolor{TauNeg}{HTML}{C8473F}
\footnotesize\setlength{\tabcolsep}{2pt}
\begin{tabular*}{\linewidth}{@{\extracolsep{\fill}}lcccccccccc@{}}
\hline
& \multicolumn{2}{c}{\textsc{Recursion}} & \multicolumn{2}{c}{\textcolor{TauNeg}{\textsc{CellFlux}}} & \multicolumn{5}{c}{\textbf{Saturated choices}} & \\
\cmidrule(lr){2-3}\cmidrule(lr){4-5}\cmidrule(lr){6-10}
{\textbf{Size}} & {Ref.} & {Recon.} & {Ref.} & {Recon.} & {Readout} & {rFID} & {PSNR} & {SSIM} & {LPIPS} & {$\bar\tau_b$} \\
\hline
512 & 0.65 & 0.64 {\scriptsize[0.62, 0.65]} & \textcolor{TauNeg}{0.18} & \textcolor{TauNeg}{0.17 {\scriptsize[0.16, 0.17]}} & 0/5 & 1/5 & 5/5 & 4/5 & 5/5 & [0.69, 0.77] \\
Tile 256 & 0.65 & 0.64 {\scriptsize[0.62, 0.65]} & \textcolor{TauNeg}{0.18} & \textcolor{TauNeg}{0.17 {\scriptsize[0.16, 0.17]}} & 0/5 & 3/5 & 5/5 & 5/5 & 5/5 & [0.74, 0.94] \\
Tile 128 & 0.65 & 0.62 {\scriptsize[0.58, 0.65]} & \textcolor{TauNeg}{0.18} & \textcolor{TauNeg}{0.17 {\scriptsize[0.16, 0.17]}} & 0/5 & 5/5 & 5/5 & 5/5 & 5/5 & [0.69, 0.86] \\
Block mean 256 & 0.65 & 0.48 {\scriptsize[0.32, 0.62]} & \textcolor{TauNeg}{0.17} & \textcolor{TauNeg}{0.16 {\scriptsize[0.15, 0.16]}} & 0/5 & 4/5 & 5/5 & 5/5 & 5/5 & [0.86, 0.91] \\
Block mean 128 & 0.63 & 0.03 {\scriptsize[$-$0.17, 0.37]} & \textcolor{TauNeg}{0.15} & \textcolor{TauNeg}{0.13 {\scriptsize[0.11, 0.14]}} & 1/5 & 5/5 & 5/5 & 5/5 & 5/5 & [0.80, 0.86] \\
\hline
\end{tabular*}
\par\vspace{10pt}
\includegraphics[width=\linewidth]{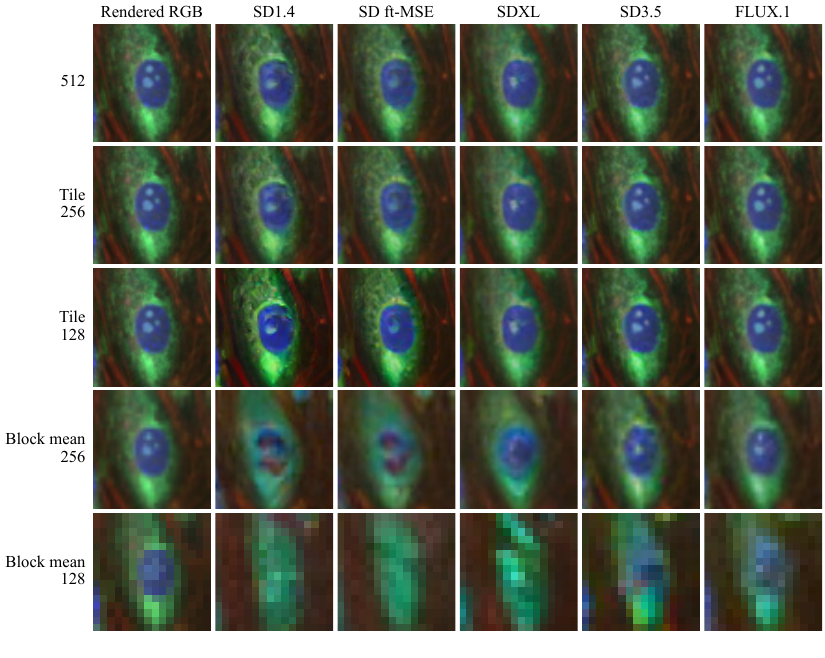}
\captionof{figure}{With tiles, cellular structure remains visible in the rendering and in its VAE reconstructions; with block means, it is lost in the reconstructions. One HUVEC512 cell under \textsc{Recursion} at 512, in tiles of 256 and 128 and at block means of 256 and 128, each picture showing the same physical window around its nucleus.}
\label{fig:readout_down}
\end{table}

\subsection{Selection Details}
\label{app:selection-details}
Tables~\ref{tab:compact_stage_readout_detail} and~\ref{tab:compact_stage_readout_detail_impa} list the readout and fidelity metrics of all 70 configurations, and Table~\ref{tab:pixel_stats} selects renderings and VAEs by image statistics.

\begin{table}[t]
\centering
\caption{(a) Entropy ranks saturated renderings lowest, but among the rest no statistic (also intensity mean, SD, local variation) picks the readout's rendering on both datasets. (b) Per rendering, PSNR, SSIM and LPIPS rank VAEs in line with $R^2_{\mathrm{rec,radial}}$ on both datasets; no statistic's preservation does. Bold: best or $p<0.05$; underlined: second; red: $>$25\% near-black or near-white; $R^2$ in (a): mean over VAEs. Black and White means in (a) repeat Table~\ref{tab:rendering_pixel_stats}; $\bar\tau_b$ of the four fidelity metrics in (b) repeats the Rad.\ column of Table~\ref{tab:compact_stage_readout}(a).}
\label{tab:pixel_stats}
\definecolor{TauNeg}{HTML}{C8473F}
\small
\setlength{\tabcolsep}{3pt}
\renewcommand{\arraystretch}{1.15}
\begin{tabular*}{\linewidth}{@{\extracolsep{\fill}}lcccc|cccc@{}}
\hline
{\textbf{(a) Rendering}} & \multicolumn{4}{c|}{\textbf{HUVEC512}} & \multicolumn{4}{c}{\textbf{IMPA96}} \\
& {Entropy} & {Black (\%)} & {White (\%)} & {$R^2_{\mathrm{rec,radial}}$} & {Entropy} & {Black (\%)} & {White (\%)} & {$R^2_{\mathrm{rec,radial}}$} \\
\hline
\textsc{MorphGen} & 5.70 & 1.69 & \underline{0.003} & 0.60 & \textbf{6.93} & \underline{1.64} & 0.06 & 0.47 \\
\textsc{CellFlux} & \textcolor{TauNeg}{0.06} & \textcolor{TauNeg}{99.63} & \textcolor{TauNeg}{\textbf{0.000}} & \textcolor{TauNeg}{0.17} & 5.79 & 22.38 & 0.10 & 0.42 \\
\textsc{Recursion} & \textbf{6.34} & \textbf{0.003} & 0.13 & \textbf{0.64} & \textcolor{TauNeg}{2.83} & \textcolor{TauNeg}{\textbf{1.32}} & \textcolor{TauNeg}{63.68} & \textcolor{TauNeg}{0.04} \\
\textsc{IMPA} & 3.88 & 12.48 & \textbf{0.000} & 0.53 & 6.28 & 3.80 & \textbf{0.000} & \textbf{0.51} \\
\textsc{FreeBridge} & 5.94 & 8.17 & 0.13 & 0.53 & 6.66 & 8.19 & 0.17 & \underline{0.49} \\
\textsc{MorphDiff} & 4.99 & 12.52 & \textbf{0.000} & 0.56 & \underline{6.87} & 4.07 & \underline{0.002} & 0.48 \\
\textsc{CellCLIP} & \underline{6.16} & \underline{0.16} & 0.07 & \underline{0.63} & \textcolor{TauNeg}{3.28} & \textcolor{TauNeg}{3.45} & \textcolor{TauNeg}{54.92} & \textcolor{TauNeg}{0.15} \\
\hline
\end{tabular*}
\par\vspace{6pt}
{\footnotesize\setlength{\tabcolsep}{2pt}
\begin{tabular*}{\linewidth}{@{\extracolsep{\fill}}lccc|ccc@{}}
\hline
{\textbf{(b) VAE}} & \multicolumn{3}{c|}{\textbf{HUVEC512}} & \multicolumn{3}{c}{\textbf{IMPA96}} \\
{\textbf{Selector}} & {Most chosen} & {Agree} & {$\bar\tau_b$} & {Most chosen} & {Agree} & {$\bar\tau_b$} \\
\hline
Native readout & FLUX.1 6/7 & ref. & ref. & FLUX.1 5/7 & ref. & ref. \\
rFID $\downarrow$ & FLUX.1 5/7 & 6/7 & \textbf{+0.54} & FLUX.1 5/7 & 5/7 & +0.29 \\
PSNR $\uparrow$ & FLUX.1 7/7 & 6/7 & \textbf{+0.74} & FLUX.1 7/7 & 5/7 & \textbf{+0.63} \\
SSIM $\uparrow$ & FLUX.1 6/7 & 6/7 & \textbf{+0.74} & FLUX.1 6/7 & 5/7 & \textbf{+0.60} \\
LPIPS $\downarrow$ & FLUX.1 7/7 & 6/7 & \textbf{+0.66} & FLUX.1 7/7 & 5/7 & \textbf{+0.49} \\
\hline
Entropy & SDXL 4/7 & 0/7 & +0.26 & SDXL 4/7 & 0/7 & +0.17 \\
Near-black & FLUX.1 3/7 & 2/7 & +0.26 & FLUX.1 4/7 & 4/7 & +0.14 \\
Near-white & SDXL 6/7 & 1/7 & \textbf{+0.57} & FLUX.1 5/7 & 5/7 & +0.26 \\
\hline
\end{tabular*}}
\end{table}
\begin{table}[t]
\centering
\caption{Values behind Table~\ref{tab:compact_stage_readout} for HUVEC512: 2,464,910 objects in 19,627 wells from 16 batches; fidelity metrics over 39,342 training images. RGB rows: readout $R^2_{\mathrm{RGB}}$ of the reader fitted on each rendering; VAE rows: fidelity of the reconstruction to the rendering, and $R^2_{\mathrm{rec}}$ of the same frozen reader. Native: the reader on the six native channels; Pooled as in Table~\ref{tab:compact_stage_readout}. Bold: best VAE per rendering.}
\label{tab:compact_stage_readout_detail}
\small
\setlength{\tabcolsep}{1.6pt}
\renewcommand{\arraystretch}{1.02}
\begin{tabular}{@{}ll@{\hspace{5pt}}cccc@{\hspace{5pt}}ccccc@{}}
\hline
& & \multicolumn{4}{c}{\textbf{Fidelity metric}} & \multicolumn{5}{c}{\textbf{Native readout $R^2$}} \\
{\textbf{Rendering}} & {\textbf{Input}} & {rFID $\downarrow$} & {PSNR $\uparrow$} & {SSIM $\uparrow$} & {LPIPS $\downarrow$} & {Intensity} & {Radial} & {Texture} & {Granularity} & {Pooled} \\
\hline
\multicolumn{2}{@{}l}{Native (six channels)} & -- & -- & -- & -- & 0.902 & 0.658 & 0.465 & 0.245 & 0.584 \\
\hline
\textsc{MorphGen} & RGB & -- & -- & -- & -- & 0.498 & 0.621 & 0.309 & 0.226 & 0.427 \\
 & SD1.4 & 5.036 & 31.69 & 0.8176 & 0.0510 & 0.454 & 0.584 & 0.256 & 0.178 & 0.382 \\
 & SD ft-MSE & 3.314 & 32.45 & 0.8337 & 0.0456 & 0.456 & 0.587 & 0.260 & 0.167 & 0.382 \\
 & SDXL & 4.703 & 33.15 & 0.8522 & 0.0493 & 0.470 & 0.588 & 0.278 & 0.157 & 0.387 \\
 & SD3.5 & 0.740 & 35.53 & 0.8904 & 0.0169 & 0.489 & 0.615 & 0.289 & \textbf{0.208} & 0.414 \\
 & FLUX.1 & \textbf{0.190} & \textbf{37.75} & \textbf{0.9313} & \textbf{0.0102} & \textbf{0.491} & \textbf{0.619} & \textbf{0.296} & 0.207 & \textbf{0.416} \\
\noalign{\vskip 2pt}
\textsc{CellFlux} & RGB & -- & -- & -- & -- & 0.332 & 0.182 & 0.248 & 0.057 & 0.219 \\
 & SD1.4 & 5.119 & 49.66 & 0.9968 & 0.0084 & 0.276 & 0.158 & 0.092 & 0.043 & 0.160 \\
 & SD ft-MSE & 2.841 & 49.16 & 0.9482 & 0.0067 & 0.282 & 0.172 & 0.114 & 0.050 & 0.176 \\
 & SDXL & 1.434 & 55.38 & \textbf{0.9970} & 0.0019 & \textbf{0.313} & 0.177 & \textbf{0.222} & \textbf{0.055} & \textbf{0.206} \\
 & SD3.5 & \textbf{0.923} & 43.04 & 0.7007 & 0.0024 & 0.247 & \textbf{0.178} & 0.182 & 0.043 & 0.180 \\
 & FLUX.1 & 1.309 & \textbf{56.39} & 0.9968 & \textbf{0.0018} & 0.302 & 0.170 & 0.194 & 0.052 & 0.196 \\
\noalign{\vskip 2pt}
\textsc{Recursion} & RGB & -- & -- & -- & -- & 0.684 & 0.652 & 0.348 & 0.227 & 0.495 \\
 & SD1.4 & 5.903 & 28.53 & 0.7647 & 0.0640 & 0.668 & 0.622 & 0.327 & 0.197 & 0.471 \\
 & SD ft-MSE & 8.194 & 29.38 & 0.7876 & 0.0602 & 0.670 & 0.627 & 0.329 & 0.178 & 0.468 \\
 & SDXL & 10.532 & 30.01 & 0.8105 & 0.0646 & 0.675 & 0.638 & 0.334 & 0.177 & 0.473 \\
 & SD3.5 & 0.531 & 32.52 & 0.8747 & 0.0216 & \textbf{0.680} & 0.648 & 0.339 & \textbf{0.211} & \textbf{0.487} \\
 & FLUX.1 & \textbf{0.239} & \textbf{34.29} & \textbf{0.9087} & \textbf{0.0139} & 0.678 & \textbf{0.649} & \textbf{0.340} & 0.204 & 0.485 \\
\noalign{\vskip 2pt}
\textsc{IMPA} & RGB & -- & -- & -- & -- & 0.755 & 0.606 & 0.390 & 0.217 & 0.513 \\
 & SD1.4 & 5.261 & 37.89 & 0.8711 & 0.0328 & 0.654 & 0.487 & 0.238 & 0.093 & 0.392 \\
 & SD ft-MSE & 2.069 & 40.11 & 0.9361 & 0.0259 & 0.669 & 0.484 & 0.245 & 0.102 & 0.397 \\
 & SDXL & 1.642 & 40.95 & 0.9450 & 0.0217 & 0.711 & 0.557 & 0.344 & 0.132 & 0.458 \\
 & SD3.5 & 2.435 & 40.70 & 0.9209 & 0.0089 & 0.700 & 0.529 & 0.347 & 0.185 & 0.460 \\
 & FLUX.1 & \textbf{0.904} & \textbf{44.51} & \textbf{0.9680} & \textbf{0.0069} & \textbf{0.733} & \textbf{0.581} & \textbf{0.355} & \textbf{0.185} & \textbf{0.485} \\
\noalign{\vskip 2pt}
\textsc{FreeBridge} & RGB & -- & -- & -- & -- & 0.284 & 0.549 & 0.186 & 0.183 & 0.314 \\
 & SD1.4 & 7.478 & 26.68 & 0.7544 & 0.0393 & 0.266 & 0.524 & 0.158 & 0.145 & 0.289 \\
 & SD ft-MSE & 5.126 & 27.34 & 0.7608 & 0.0359 & 0.274 & 0.528 & 0.161 & 0.144 & 0.293 \\
 & SDXL & 7.565 & 27.97 & 0.7715 & 0.0359 & 0.264 & 0.532 & 0.161 & 0.133 & 0.288 \\
 & SD3.5 & \textbf{0.727} & 30.46 & 0.8223 & 0.0137 & 0.277 & 0.537 & \textbf{0.177} & 0.159 & 0.302 \\
 & FLUX.1 & 1.405 & \textbf{31.94} & \textbf{0.8879} & \textbf{0.0096} & \textbf{0.280} & \textbf{0.546} & 0.174 & \textbf{0.162} & \textbf{0.305} \\
\noalign{\vskip 2pt}
\textsc{MorphDiff} & RGB & -- & -- & -- & -- & 0.436 & 0.584 & 0.272 & 0.212 & 0.393 \\
 & SD1.4 & 5.851 & 34.49 & 0.8344 & 0.0516 & 0.398 & 0.553 & 0.245 & 0.170 & 0.359 \\
 & SD ft-MSE & 2.954 & 35.43 & 0.8817 & 0.0426 & 0.398 & 0.552 & 0.250 & 0.175 & 0.362 \\
 & SDXL & 5.260 & 36.48 & 0.8983 & 0.0415 & 0.412 & 0.563 & 0.254 & 0.161 & 0.365 \\
 & SD3.5 & 0.785 & 38.06 & 0.9016 & 0.0139 & 0.424 & 0.572 & 0.263 & 0.193 & 0.380 \\
 & FLUX.1 & \textbf{0.270} & \textbf{40.58} & \textbf{0.9519} & \textbf{0.0095} & \textbf{0.428} & \textbf{0.579} & \textbf{0.264} & \textbf{0.194} & \textbf{0.384} \\
\noalign{\vskip 2pt}
\textsc{CellCLIP} & RGB & -- & -- & -- & -- & 0.682 & 0.646 & 0.346 & 0.232 & 0.495 \\
 & SD1.4 & 5.574 & 28.93 & 0.7798 & 0.0603 & 0.662 & 0.615 & 0.322 & 0.199 & 0.468 \\
 & SD ft-MSE & 7.121 & 29.77 & 0.8012 & 0.0558 & 0.663 & 0.618 & 0.323 & 0.183 & 0.465 \\
 & SDXL & 9.109 & 30.43 & 0.8225 & 0.0588 & 0.672 & 0.631 & 0.331 & 0.181 & 0.472 \\
 & SD3.5 & 0.535 & 32.93 & 0.8798 & 0.0197 & 0.676 & 0.642 & 0.336 & \textbf{0.216} & \textbf{0.486} \\
 & FLUX.1 & \textbf{0.237} & \textbf{34.61} & \textbf{0.9110} & \textbf{0.0129} & \textbf{0.677} & \textbf{0.643} & \textbf{0.337} & 0.209 & 0.485 \\
\hline
\end{tabular}
\end{table}

\begin{table}[t]
\centering
\caption{Values behind Table~\ref{tab:compact_stage_readout} for IMPA96: 237,600 objects in 3,460 wells from 3 batches; fidelity metrics over 136,673 training images. Rows and columns as in Table~\ref{tab:compact_stage_readout_detail}.}
\label{tab:compact_stage_readout_detail_impa}
\small
\setlength{\tabcolsep}{1.6pt}
\renewcommand{\arraystretch}{1.02}
\begin{tabular}{@{}ll@{\hspace{5pt}}cccc@{\hspace{5pt}}ccccc@{}}
\hline
& & \multicolumn{4}{c}{\textbf{Fidelity metric}} & \multicolumn{5}{c}{\textbf{Native readout $R^2$}} \\
{\textbf{Rendering}} & {\textbf{Input}} & {rFID $\downarrow$} & {PSNR $\uparrow$} & {SSIM $\uparrow$} & {LPIPS $\downarrow$} & {Intensity} & {Radial} & {Texture} & {Granularity} & {Pooled} \\
\hline
\multicolumn{2}{@{}l}{Native (six channels)} & -- & -- & -- & -- & 0.861 & 0.552 & 0.364 & 0.248 & 0.609 \\
\hline
\textsc{MorphGen} & RGB & -- & -- & -- & -- & 0.525 & 0.496 & 0.306 & 0.189 & 0.478 \\
 & SD1.4 & 56.874 & 22.45 & 0.5293 & 0.1225 & 0.396 & 0.422 & 0.122 & 0.044 & 0.325 \\
 & SD ft-MSE & 49.723 & 24.56 & 0.6101 & 0.1093 & 0.440 & 0.462 & 0.246 & 0.106 & 0.408 \\
 & SDXL & 37.250 & 25.87 & 0.6504 & 0.1107 & 0.436 & 0.474 & 0.238 & 0.077 & 0.403 \\
 & SD3.5 & 27.704 & 27.01 & 0.7661 & 0.0470 & \textbf{0.504} & 0.480 & 0.271 & 0.158 & 0.445 \\
 & FLUX.1 & \textbf{21.130} & \textbf{30.82} & \textbf{0.8544} & \textbf{0.0192} & 0.504 & \textbf{0.492} & \textbf{0.297} & \textbf{0.173} & \textbf{0.465} \\
\noalign{\vskip 2pt}
\textsc{CellFlux} & RGB & -- & -- & -- & -- & 0.695 & 0.441 & 0.299 & 0.154 & 0.469 \\
 & SD1.4 & 43.353 & 24.15 & 0.5672 & 0.0979 & 0.656 & 0.407 & 0.254 & 0.136 & 0.427 \\
 & SD ft-MSE & 35.974 & 26.00 & 0.6185 & 0.0802 & 0.678 & 0.417 & 0.270 & 0.130 & 0.440 \\
 & SDXL & 33.649 & 26.45 & 0.6820 & 0.0878 & 0.681 & 0.422 & 0.259 & 0.124 & 0.438 \\
 & SD3.5 & 23.827 & 28.03 & 0.7971 & 0.0379 & 0.672 & 0.422 & 0.269 & \textbf{0.144} & 0.445 \\
 & FLUX.1 & \textbf{22.900} & \textbf{31.48} & \textbf{0.8235} & \textbf{0.0139} & \textbf{0.688} & \textbf{0.432} & \textbf{0.290} & 0.143 & \textbf{0.459} \\
\noalign{\vskip 2pt}
\textsc{Recursion} & RGB & -- & -- & -- & -- & 0.073 & 0.041 & $-$0.032 & 0.100 & 0.135 \\
 & SD1.4 & 20.077 & 27.13 & 0.8647 & 0.0323 & 0.098 & 0.033 & $-$0.026 & 0.099 & 0.136 \\
 & SD ft-MSE & 20.760 & 28.72 & 0.8703 & 0.0315 & \textbf{0.102} & \textbf{0.057} & \textbf{$-$0.007} & 0.107 & \textbf{0.153} \\
 & SDXL & 18.676 & 28.95 & 0.8914 & 0.0257 & 0.099 & 0.048 & $-$0.012 & 0.105 & 0.148 \\
 & SD3.5 & \textbf{15.356} & 30.68 & \textbf{0.9204} & 0.0154 & 0.063 & 0.007 & $-$0.057 & 0.099 & 0.114 \\
 & FLUX.1 & 25.774 & \textbf{30.96} & 0.9170 & \textbf{0.0117} & 0.099 & 0.054 & $-$0.010 & \textbf{0.110} & 0.149 \\
\noalign{\vskip 2pt}
\textsc{IMPA} & RGB & -- & -- & -- & -- & 0.782 & 0.558 & 0.390 & 0.234 & 0.587 \\
 & SD1.4 & 31.408 & 23.46 & 0.5421 & 0.0906 & 0.463 & 0.426 & $-$0.046 & 0.094 & 0.261 \\
 & SD ft-MSE & 39.003 & 25.89 & 0.6179 & 0.0692 & 0.684 & 0.508 & 0.296 & 0.183 & 0.502 \\
 & SDXL & 27.265 & 27.14 & 0.6629 & 0.0640 & 0.765 & 0.543 & 0.343 & 0.193 & 0.554 \\
 & SD3.5 & 25.035 & 27.70 & 0.7509 & 0.0277 & 0.734 & 0.528 & 0.309 & 0.215 & 0.532 \\
 & FLUX.1 & \textbf{17.121} & \textbf{31.34} & \textbf{0.8229} & \textbf{0.0105} & \textbf{0.776} & \textbf{0.553} & \textbf{0.384} & \textbf{0.221} & \textbf{0.582} \\
\noalign{\vskip 2pt}
\textsc{FreeBridge} & RGB & -- & -- & -- & -- & 0.403 & 0.512 & 0.292 & 0.155 & 0.439 \\
 & SD1.4 & 32.450 & 21.86 & 0.5570 & 0.0716 & 0.243 & 0.462 & 0.210 & 0.102 & 0.356 \\
 & SD ft-MSE & 42.405 & 23.43 & 0.6040 & 0.0666 & 0.300 & 0.483 & 0.240 & 0.107 & 0.382 \\
 & SDXL & 35.844 & 23.79 & 0.6351 & 0.0719 & 0.297 & 0.494 & 0.253 & 0.099 & 0.386 \\
 & SD3.5 & 34.680 & 25.39 & 0.7702 & 0.0289 & 0.299 & 0.485 & 0.240 & 0.128 & 0.391 \\
 & FLUX.1 & \textbf{25.656} & \textbf{28.66} & \textbf{0.8184} & \textbf{0.0113} & \textbf{0.371} & \textbf{0.509} & \textbf{0.271} & \textbf{0.138} & \textbf{0.424} \\
\noalign{\vskip 2pt}
\textsc{MorphDiff} & RGB & -- & -- & -- & -- & 0.542 & 0.524 & 0.330 & 0.185 & 0.495 \\
 & SD1.4 & 41.562 & 21.90 & 0.5235 & 0.1045 & 0.354 & 0.409 & 0.045 & $-$0.007 & 0.310 \\
 & SD ft-MSE & 42.321 & 23.88 & 0.5973 & 0.0945 & 0.478 & 0.477 & 0.243 & 0.125 & 0.434 \\
 & SDXL & 30.699 & 25.08 & 0.6444 & 0.0980 & \textbf{0.532} & 0.504 & 0.291 & 0.154 & 0.468 \\
 & SD3.5 & 25.107 & 26.44 & 0.7648 & 0.0372 & 0.494 & 0.494 & 0.264 & 0.151 & 0.456 \\
 & FLUX.1 & \textbf{23.330} & \textbf{29.96} & \textbf{0.8266} & \textbf{0.0143} & 0.530 & \textbf{0.519} & \textbf{0.317} & \textbf{0.173} & \textbf{0.486} \\
\noalign{\vskip 2pt}
\textsc{CellCLIP} & RGB & -- & -- & -- & -- & 0.076 & 0.149 & $-$0.123 & $-$0.023 & 0.073 \\
 & SD1.4 & 20.635 & 25.12 & 0.7949 & 0.0463 & 0.148 & 0.153 & $-$0.055 & $-$0.044 & 0.112 \\
 & SD ft-MSE & 23.826 & 26.43 & 0.8049 & 0.0453 & \textbf{0.197} & \textbf{0.165} & \textbf{0.003} & $-$0.018 & \textbf{0.162} \\
 & SDXL & 21.259 & 26.46 & 0.8321 & 0.0418 & 0.164 & 0.157 & $-$0.045 & \textbf{$-$0.003} & 0.136 \\
 & SD3.5 & \textbf{16.402} & 28.24 & 0.8825 & 0.0206 & 0.073 & 0.129 & $-$0.133 & $-$0.043 & 0.052 \\
 & FLUX.1 & 25.650 & \textbf{29.13} & \textbf{0.8827} & \textbf{0.0121} & 0.148 & 0.160 & $-$0.057 & $-$0.040 & 0.116 \\
\hline
\end{tabular}
\end{table}

\clearpage

\section{Generator Training and Evaluation}
\label{app:generator-design}

\subsection{Data and Input Representations}
\label{app:generator-inputs}

\paragraph{HUVEC512.}
We train six-channel pixel-space and RGB latent-space generators on 35,376 treated $512\times512$ sites from RxRx1 batches 01--16, covering 1,108 siRNA conditions~\citep{rxrx1dataset}.
The latent models combine seven rendering protocols with five frozen VAEs.
Evaluation uses the 1,032 conditions supported by the released MorphoDiff conditioning tables.
Of the 17,692 treated sites in batches 17--24, 16,476 belong to these conditions.
This restriction applies only to evaluation; generator training retains all 1,108 conditions.

\paragraph{IMPA96.}
We train on the released IMPA split~\citep{palma2025predicting}, whose metadata list 122,678 treated $96\times96$ training crops with 1,042 perturbation labels.
Evaluation uses the 100-perturbation subset of \textit{CellFlux}~\citep{cellfluxV1}; its released files give 2,942 treated test crops from 300 wells.
Controls are excluded throughout generation evaluation.
The published crop split shares wells and source sites between training and testing; retrieval measures condition fidelity within that benchmark, while HUVEC512 provides the held-out-batch comparison for our generators.

\paragraph{Latent inputs.}
Rendered RGB inputs are mapped to $[-1,1]$ and encoded once with a frozen VAE.
We draw one posterior sample per training image, apply the released shift and scaling constants in Table~\ref{tab:generator-latent-scaling}, and cache the result.
Cached latents are reused throughout training.
No data augmentation is applied to either representation.

\begin{table}[!htbp]
\centering
\caption{Latent channels and released normalization constants. For a posterior sample $z$, the training representation is $(z-b)s$; this transformation is inverted before VAE decoding.}
\label{tab:generator-latent-scaling}
\small
\setlength{\tabcolsep}{8pt}
\renewcommand{\arraystretch}{1.12}
\begin{tabular}{@{}lrrr@{}}
\hline
\textbf{VAE} & \textbf{Channels} & \textbf{Scale $s$} & \textbf{Shift $b$} \\
\hline
SD1.4 & 4 & 0.18215 & 0 \\
SD ft-MSE & 4 & 0.18215 & 0 \\
SDXL & 4 & 0.13025 & 0 \\
SD3.5 & 16 & 1.5305 & 0.0609 \\
FLUX.1 & 16 & 0.3611 & 0.1159 \\
\hline
\end{tabular}
\end{table}

\subsection{Generator Architecture}
\label{app:generator-architecture}

\paragraph{Shared architecture.}
We adapt DeCo's coarse-resolution transformer and dense, attention-free decoder~\citep{ma2026deco}, using the dimensions in Table~\ref{tab:generator-architecture}.
The transformer uses fixed two-dimensional sine--cosine positions, AdaLN-Zero blocks, affine-free LayerNorm, and GELU MLPs.
A 256-dimensional sinusoidal embedding of $1000t$ passes through a $256\rightarrow768\rightarrow768$ SiLU MLP and is added to the learned siRNA embedding to condition the transformer.
Dense features sum linear projections of the noisy input and 32-dimensional spatial sine--cosine embeddings.
Each decoder block uses a SiLU MLP and a separate token-to-dense conditioning projection.

\begin{table}[!htbp]
\centering
\caption{Generator configurations for HUVEC512. Parameter counts include the learned siRNA embeddings and exclude the frozen VAE. The two latent counts correspond to 4 and 16 latent channels, respectively.}
\label{tab:generator-architecture}
\small
\setlength{\tabcolsep}{5pt}
\renewcommand{\arraystretch}{1.12}
\begin{tabular*}{\linewidth}{@{\extracolsep{\fill}}lcc@{}}
\hline
\textbf{Setting} & \textbf{Pixel space} & \textbf{RGB latent space} \\
\hline
Generator input & $6\times512\times512$ & $C_z\times64\times64$ \\
Input channels & 6 & $C_z\in\{4,16\}$ \\
Transformer patch size & $16\times16$ & $2\times2$ \\
Transformer tokens & 1,024 & 1,024 \\
Transformer depth / width & 10 / 768 & 10 / 768 \\
Attention heads / head dimension & 12 / 64 & 12 / 64 \\
Transformer MLP width & 3,072 & 3,072 \\
Query / key normalization & RMSNorm & None \\
Dense decoder grid & $512\times512$ & $64\times64$ \\
Decoder depth / width & 4 / 32 & 4 / 32 \\
Decoder MLP width & 128 & 128 \\
Token-to-dense projection & $768\rightarrow8{,}192$ & $768\rightarrow128$ \\
Decoder spatial convolution & $7\times7$ depthwise & None \\
Trainable parameters (M) & 134.456 & 108.476 / 108.513 \\
\hline
\end{tabular*}
\end{table}

\paragraph{Native pixel decoder.}
To address visible patch seams with a pointwise pixel decoder, we insert a $7\times7$ depthwise convolution after adaptive normalization and before each decoder MLP:
\begin{equation}
 h_{\ell+1}=h_\ell+\alpha_\ell\odot\operatorname{MLP}_\ell\!\left(
 \operatorname{DWConv}_{7\times7,\ell}\!\left[
 (1+\gamma_\ell)\odot\operatorname{LN}(h_\ell)+\beta_\ell
 \right]\right).
 \label{eq:pixel-decoder-mixing}
\end{equation}
Here $h_\ell$ has 32 channels; modulation comes from projected transformer features and the time embedding.
The convolution spans the full spatial grid across patch boundaries and is identity-initialized.
The output is a six-channel velocity field.

\paragraph{Attention normalization.}
The pixel model uses per-head query/key RMSNorm.
Latent models omit query/key normalization.

\paragraph{Latent decoder.}
The latent generator uses a pointwise dense decoder without spatial convolution; the frozen VAE decodes its output to RGB.
On HUVEC512, both representations use 1,024 transformer tokens, while the dense grid is $512\times512$ for pixels and $64\times64$ for latents.

\paragraph{IMPA96 configuration.}
Pixel inputs are $6\times96\times96$ with $16\times16$ patches; latent inputs are $C_z\times12\times12$ with $2\times2$ patches, giving 36 tokens in either case.
All other architectural settings follow Table~\ref{tab:generator-architecture}.

\subsection{Training and Sampling}
\label{app:generator-training}

\paragraph{Training objective.}
Let $x\in\mathbb{R}^{C\times H\times W}$ denote either the normalized native image or the scaled VAE latent, and let $c$ be its siRNA label.
We sample $\epsilon\sim\mathcal{N}(0,I)$ and $t=\operatorname{sigmoid}(u)$ with $u\sim\mathcal{N}(0,1)$, and minimize the mean squared velocity error along the linear interpolation:
\begin{equation}
 x_t=(1-t)\epsilon+tx,\qquad
 \mathcal{L}=\mathbb{E}\!\left[
 \frac{\left\|v_\theta(x_t,t,c)-(x-\epsilon)\right\|_2^2}{CHW}
 \right].
 \label{eq:generator-flow-objective}
\end{equation}
This is the only training loss; the siRNA label is replaced by a learned null label with probability 0.1.

\paragraph{Optimization.}
All CPGENeval models train for 100k updates using AdamW with $(\beta_1,\beta_2)=(0.9,0.999)$, zero weight decay, and gradient clipping at 10.
Both representations use batch size 64 and learning rate $10^{-4}$ on HUVEC512, or batch size 256 and learning rate $5\times10^{-4}$ on IMPA96, without gradient accumulation.
The learning rate increases linearly for 500 updates and then remains constant.
The main comparison uses raw (non-EMA) weights at 100k updates.

\paragraph{Sampling.}
We integrate from $t=0$ to $t=1$ using 50 uniform Euler steps.
We sample from the conditional prediction alone, without classifier-free guidance (guidance weight $w=1$).
Each checkpoint supplies 32 images per HUVEC512 condition (33,024 total), or counts matched to the released IMPA96 test rows (2,942 total).
Each reported result uses one generated pool per checkpoint.

\paragraph{Extended pixel training.}
We extend the HUVEC512 pixel model to 300k updates with all other training, sampling, and evaluation settings unchanged, saving and evaluating every 20k updates for 15 checkpoints.

\paragraph{Training to 500k updates.} We further train the HUVEC512 pixel generator and an SD1.4 latent generator to 500k updates. Under \textsc{Recursion}, pixel retrieval is 3.93\% mAP at 300k and 4.01\% at 500k, with a peak of 4.47\% at 440k. SD1.4 latent retrieval is 5.50\% at 300k and 5.09\% at 500k, and stays between 5.0\% and 5.6\% from 200k on. The gap narrows to about one point.

\paragraph{Published IMPA96 outputs.}
We evaluate RGB outputs for \textit{CellFlux}, \textit{IMPA}, and \textit{PhenDiff} distributed by the \textit{CellFlux} authors~\citep{cellfluxV1,palma2025predicting,bourou2024phendiff}, matched to the same 2,942 test rows in the released RGB evaluation space.
The \textit{IMPA} and \textit{PhenDiff} images come from this baseline release, rather than the respective original projects.
We use these images directly; our training budget and sampling settings apply only to CPGENeval models.
Our \textit{CellFlux} gFID of 33.02 and \textit{PhenDiff} gFID of 65.94 match the paper's 33.0 and 65.9 at its reporting precision; \textit{IMPA} gives 36.14 rather than 41.6, so we report scores recomputed from the released outputs throughout.

\paragraph{\textit{MorphoDiff}.}
We sample the released conditional All Batches checkpoint for RxRx1 HUVEC~\citep{MorphoDiff} using its perturbation embeddings and a DDPM scheduler.
We use 50 sampling steps without classifier-free guidance.
We evaluate the first 32 images per shared condition against the \textsc{Recursion}-rendered real reference.
The checkpoint was trained across HUVEC batches; this comparison does not establish held-out-batch generalization for \textit{MorphoDiff}.

\subsection{Generation Evaluation}
\label{app:generation-evaluation}

\paragraph{Features and gFID.}
HUVEC512 uses the ADM evaluator's~\citep{dhariwal2021diffusion} frozen TensorFlow Inception-v3 graph and its 2,048-dimensional final average-pooling features.\footnote{\url{https://github.com/openai/guided-diffusion/tree/main/evaluations}}
Pooled gFID~\citep{heusel2017gans} uses feature means and sample covariances over all generated and evaluation images, without feature standardization.
Real and generated images use the same rendering within each comparison.
The same six-channel pixel outputs are rendered under each protocol, with a correspondingly rendered real reference.

For IMPA96, we follow the released CellFlux FID implementation, which uses TorchMetrics and torch-fidelity.
The \textsc{CellFlux} real-image loader retains the release's stochastic dequantization, mixing, clipping, and integer conversion; other protocols replace only the renderer.
Reconstruction and readout experiments instead use deterministic \textsc{CellFlux} rendering without dequantization noise.

\paragraph{Perturbation retrieval.}
A query is the mean generated feature vector for one condition; a gallery entry is the mean real feature vector for one evaluation well.
For HUVEC512, we retain the first $n_c$ generated draws per condition, where $n_c$ is its real training-site count, giving 32,946 query images and 1,032 query profiles.
The gallery contains 8,238 wells, each averaging two sites.
For IMPA96, all 2,942 generated crops form 100 queries, and real test crops are averaged into 300 well profiles.
Feature means and population standard deviations are fitted only on the protocol-matched real training subset: 32,946 HUVEC512 sites or 11,730 IMPA96 crops. Query and gallery means are standardized and $\ell_2$-normalized, then ranked by cosine similarity.
Wells with the same perturbation as the query are positives.
Average precision groups equal scores at the same threshold; mAP averages AP equally across conditions.
IMPA96 mAP is our additional analysis, not a metric reproduced from CellFlux.

\paragraph{References and uncertainty.}
The real-data reference replaces generated queries with condition means from real training images, keeping the gallery and preprocessing fixed; HUVEC512 mAP ranges from 0.865\% to 9.640\% across protocols.
Chance references use 1,000 permutations of query labels with feature scores fixed: globally on both datasets and additionally within the four co-plate condition groups on HUVEC512.
Model-wise permutation means range from 0.204\% to 0.243\% on HUVEC512 (0.204\%--0.249\% within co-plate groups) and 2.684\% to 2.970\% on IMPA96 (Table~\ref{tab:retrieval-chance}).
HUVEC512 intervals use 1,000 paired resamples of entire gallery batches and query conditions, omitting queries without positive wells in a resample.
For IMPA96, 10,000 paired resamples of its 100 query conditions hold the gallery fixed.
Intervals use the 2.5th and 97.5th percentiles, with the same draws across models; they condition on the trained checkpoints and generated images and are not adjusted for multiple comparisons.

\begin{table}[!htbp]
\centering
\small
\setlength{\tabcolsep}{4pt}
\caption{Chance retrieval mAP (\%). Entries are ranges of model-wise means over 1,000 label permutations, not confidence intervals. HUVEC512 includes the main pixel and RGB latent models; IMPA96 additionally includes the CellFlux-distributed outputs in the \textsc{CellFlux} row. Co-plate permutations preserve groups of conditions that share training plates.}
\label{tab:retrieval-chance}
\begin{tabular*}{\linewidth}{@{\extracolsep{\fill}}lccc@{}}
\hline
Protocol & HUVEC512 global & HUVEC512 co-plate & IMPA96 global \\
\hline
\textsc{MorphGen} & 0.223--0.232 & 0.228--0.245 & 2.844--2.925 \\
\textsc{CellFlux} & 0.204--0.206 & 0.204--0.207 & 2.684--2.968 \\
\textsc{Recursion} & 0.224--0.235 & 0.226--0.246 & 2.820--2.848 \\
\textsc{IMPA} & 0.225--0.232 & 0.227--0.239 & 2.853--2.970 \\
\textsc{FreeBridge} & 0.231--0.243 & 0.233--0.249 & 2.886--2.928 \\
\textsc{MorphDiff} & 0.217--0.232 & 0.219--0.240 & 2.855--2.916 \\
\textsc{CellCLIP} & 0.222--0.233 & 0.224--0.245 & 2.811--2.830 \\
\hline
\end{tabular*}
\end{table}

\paragraph{Paired mAP differences.}
\label{app:paired-map-differences}
Table~\ref{tab:generation-paired-map} reports the within-protocol contrasts discussed in Section~\ref{sec:generation}.
Both HUVEC512 intervals include zero, so these two rankings are not resolved.
The IMPA96 query-bootstrap intervals exclude zero, with the SD3.5--Pixel lower bound close to zero.

\begin{table}[!htbp]
\centering
\small
\setlength{\tabcolsep}{3pt}
\caption{Paired retrieval differences in percentage points: first model minus second. HUVEC512 resamples gallery batches and query conditions; IMPA96 resamples query conditions with the gallery fixed.}
\label{tab:generation-paired-map}
\begin{tabular*}{\linewidth}{@{\extracolsep{\fill}}lllr@{}}
\hline
Dataset & Protocol & Comparison & $\Delta$ mAP [95\% CI] \\
\hline
HUVEC512 & \textsc{Recursion} & SD1.4 $-$ SD3.5 & $0.48\;[-1.33,\,2.78]$ \\
HUVEC512 & \textsc{CellCLIP} & SD1.4 $-$ SD3.5 & $0.97\;[-0.75,\,3.39]$ \\
\hline
IMPA96 & \textsc{Recursion} & SD1.4 $-$ SD3.5 & $3.39\;[0.85,\,5.89]$ \\
IMPA96 & \textsc{IMPA} & SD3.5 $-$ Pixel & $3.03\;[0.06,\,6.07]$ \\
IMPA96 & \textsc{CellFlux} & Released \textit{IMPA} $-$ \textit{CellFlux} & $7.39\;[4.98,\,9.99]$ \\
\hline
\end{tabular*}
\end{table}

\subsection{Feature Spaces and Selectors}
\label{app:generation-feature-spaces}
Table~\ref{tab:readout_generation_full} extends Table~\ref{tab:readout_generation} to FD and to IMPA96, whose test crops share fields of view with training (part a), and part (b) repeats the analysis for the choice of VAE with the rendering fixed. Table~\ref{tab:multispace_reversal} recomputes the comparisons of Section~\ref{sec:generation} with ConvNeXt, CLIP, DINOv2 and uniDINO features and, for the released models, with the CellProfiler targets of Section~\ref{sec:low_rfid_cell_features} measured on regenerated six-channel pools; its last row counts the HUVEC512 within-rendering contrasts.

\begin{table}[!htbp]
\centering
\caption{(a) Per VAE, the readout ranks renderings like their generators'{} retrieval on HUVEC512 but not in the natural-image spaces on IMPA96. (b) Per rendering, every score ranks VAEs against retrieval on HUVEC512; on IMPA96 the relation is mostly positive but rarely significant. Mean Kendall $\tau_b$ with generator mAP or FD (positive: higher mAP or lower FD; bold: $p<0.05$); in (a), FD references differ by rendering. $^{\dagger}$OpenPhenom (HUVEC512); uniDINO~\citep{morelli2025unidino} on rendered planes (IMPA96). The HUVEC512 retrieval block of (a) repeats Table~\ref{tab:readout_generation}.}
\label{tab:readout_generation_full}
\footnotesize\setlength{\tabcolsep}{3pt}
\renewcommand{\arraystretch}{1.15}
\begin{tabular*}{\linewidth}{@{\extracolsep{\fill}}lccccc|ccccc@{}}
\hline
{\textbf{(a) Choosing}} & \multicolumn{5}{c|}{\textbf{Generated: retrieval mAP}} & \multicolumn{5}{c}{\textbf{Generated: FD}} \\
{\textbf{the rendering}} & {{\scriptsize Inception}} & {{\scriptsize ConvNeXt}} & {{\scriptsize CLIP}} & {{\scriptsize DINOv2}} & {{\scriptsize Microscopy$^{\dagger}$}} & {{\scriptsize Inception}} & {{\scriptsize ConvNeXt}} & {{\scriptsize CLIP}} & {{\scriptsize DINOv2}} & {{\scriptsize Microscopy$^{\dagger}$}} \\
\hline
\multicolumn{6}{@{}l|}{\textit{HUVEC512 (held-out batches)}} & \multicolumn{5}{c}{} \\
$R^2_{\mathrm{RGB,radial}}$ & \textbf{+0.58} & \textbf{+0.31} & \textbf{+0.60} & \textbf{+0.81} & \textbf{+0.52} & \textbf{\boldmath$-$0.31} & +0.28 & \textbf{+0.31} & \textbf{+0.83} & \textbf{+0.50} \\
rFID $\downarrow$ & $-$0.01 & +0.14 & $-$0.10 & $-$0.05 & \textbf{\boldmath$-$0.30} & +0.24 & \textbf{+0.30} & $-$0.12 & +0.01 & $-$0.20 \\
PSNR $\uparrow$ & \textbf{\boldmath$-$0.35} & $-$0.16 & \textbf{\boldmath$-$0.60} & \textbf{\boldmath$-$0.39} & \textbf{\boldmath$-$0.60} & \textbf{+0.47} & +0.03 & \textbf{\boldmath$-$0.47} & \textbf{\boldmath$-$0.37} & \textbf{\boldmath$-$0.66} \\
SSIM $\uparrow$ & $-$0.24 & $-$0.05 & \textbf{\boldmath$-$0.49} & $-$0.28 & \textbf{\boldmath$-$0.49} & \textbf{+0.35} & +0.14 & \textbf{\boldmath$-$0.35} & $-$0.26 & \textbf{\boldmath$-$0.54} \\
LPIPS $\downarrow$ & \textbf{\boldmath$-$0.50} & \textbf{\boldmath$-$0.31} & \textbf{\boldmath$-$0.64} & \textbf{\boldmath$-$0.66} & \textbf{\boldmath$-$0.71} & \textbf{+0.47} & \textbf{\boldmath$-$0.31} & \textbf{\boldmath$-$0.43} & \textbf{\boldmath$-$0.71} & \textbf{\boldmath$-$0.73} \\
\multicolumn{6}{@{}l|}{\textit{IMPA96 (shared fields of view)}} & \multicolumn{5}{c}{} \\
$R^2_{\mathrm{RGB,radial}}$ & $-$0.05 & $-$0.07 & +0.01 & $-$0.03 & \textbf{+0.28} & $-$0.28 & +0.09 & \textbf{\boldmath$-$0.35} & \textbf{\boldmath$-$0.39} & +0.14 \\
rFID $\downarrow$ & +0.14 & +0.01 & \textbf{+0.31} & \textbf{+0.39} & $-$0.03 & \textbf{+0.60} & +0.28 & +0.22 & \textbf{+0.30} & $-$0.12 \\
PSNR $\uparrow$ & $-$0.07 & $-$0.01 & +0.22 & +0.18 & $-$0.24 & \textbf{+0.50} & +0.26 & +0.16 & \textbf{+0.39} & $-$0.22 \\
SSIM $\uparrow$ & +0.07 & +0.09 & +0.20 & +0.20 & $-$0.18 & \textbf{+0.49} & +0.12 & \textbf{+0.37} & \textbf{+0.45} & $-$0.12 \\
LPIPS $\downarrow$ & +0.28 & +0.07 & \textbf{+0.56} & \textbf{+0.49} & \textbf{\boldmath$-$0.43} & \textbf{+0.77} & +0.03 & \textbf{+0.54} & \textbf{+0.31} & \textbf{\boldmath$-$0.41} \\
\hline
\end{tabular*}
\par\medskip
\begin{tabular*}{\linewidth}{@{\extracolsep{\fill}}lccccc|ccccc@{}}
\hline
{\textbf{(b) Choosing}} & \multicolumn{5}{c|}{\textbf{Generated: retrieval mAP}} & \multicolumn{5}{c}{\textbf{Generated: FD}} \\
{\textbf{the VAE}} & {{\scriptsize Inception}} & {{\scriptsize ConvNeXt}} & {{\scriptsize CLIP}} & {{\scriptsize DINOv2}} & {{\scriptsize Microscopy$^{\dagger}$}} & {{\scriptsize Inception}} & {{\scriptsize ConvNeXt}} & {{\scriptsize CLIP}} & {{\scriptsize DINOv2}} & {{\scriptsize Microscopy$^{\dagger}$}} \\
\hline
\multicolumn{6}{@{}l|}{\textit{HUVEC512 (held-out batches)}} & \multicolumn{5}{c}{} \\
$R^2_{\mathrm{rec,radial}}$ & \textbf{\boldmath$-$0.34} & $-$0.11 & \textbf{\boldmath$-$0.46} & \textbf{\boldmath$-$0.60} & \textbf{\boldmath$-$0.66} & $-$0.29 & +0.14 & \textbf{\boldmath$-$0.37} & \textbf{\boldmath$-$0.63} & \textbf{\boldmath$-$0.69} \\
rFID $\downarrow$ & \textbf{\boldmath$-$0.40} & \textbf{\boldmath$-$0.40} & \textbf{\boldmath$-$0.40} & \textbf{\boldmath$-$0.60} & \textbf{\boldmath$-$0.60} & \textbf{\boldmath$-$0.34} & $-$0.09 & $-$0.20 & \textbf{\boldmath$-$0.40} & \textbf{\boldmath$-$0.57} \\
PSNR $\uparrow$ & \textbf{\boldmath$-$0.37} & $-$0.09 & \textbf{\boldmath$-$0.49} & \textbf{\boldmath$-$0.57} & \textbf{\boldmath$-$0.69} & $-$0.14 & +0.17 & $-$0.17 & \textbf{\boldmath$-$0.37} & \textbf{\boldmath$-$0.66} \\
SSIM $\uparrow$ & \textbf{\boldmath$-$0.37} & $-$0.09 & \textbf{\boldmath$-$0.43} & \textbf{\boldmath$-$0.51} & \textbf{\boldmath$-$0.69} & $-$0.20 & +0.17 & $-$0.11 & \textbf{\boldmath$-$0.37} & \textbf{\boldmath$-$0.66} \\
LPIPS $\downarrow$ & \textbf{\boldmath$-$0.40} & $-$0.23 & \textbf{\boldmath$-$0.46} & \textbf{\boldmath$-$0.60} & \textbf{\boldmath$-$0.71} & $-$0.29 & +0.09 & $-$0.20 & \textbf{\boldmath$-$0.40} & \textbf{\boldmath$-$0.63} \\
\multicolumn{6}{@{}l|}{\textit{IMPA96 (shared fields of view)}} & \multicolumn{5}{c}{} \\
$R^2_{\mathrm{rec,radial}}$ & +0.11 & +0.23 & +0.09 & +0.20 & +0.17 & $-$0.11 & +0.23 & +0.17 & +0.20 & +0.06 \\
rFID $\downarrow$ & +0.20 & +0.26 & +0.29 & +0.11 & +0.14 & +0.26 & \textbf{+0.49} & \textbf{+0.31} & \textbf{+0.34} & \textbf{+0.31} \\
PSNR $\uparrow$ & +0.03 & +0.14 & +0.23 & +0.11 & +0.31 & +0.03 & \textbf{+0.43} & \textbf{+0.43} & \textbf{+0.34} & +0.20 \\
SSIM $\uparrow$ & +0.06 & +0.11 & +0.26 & +0.09 & +0.29 & +0.06 & \textbf{+0.46} & \textbf{+0.46} & \textbf{+0.37} & +0.23 \\
LPIPS $\downarrow$ & +0.06 & +0.29 & \textbf{+0.37} & +0.26 & \textbf{+0.46} & +0.17 & \textbf{+0.46} & \textbf{+0.51} & \textbf{+0.43} & +0.23 \\
\hline
\end{tabular*}
\end{table}

\begin{table}[!htbp]
\centering
\caption{The reversal between the released models holds in every feature space; the reversals among our generators hold in some spaces only. mAP difference (pp, first $-$ second), bold if its paired 95\% interval excludes zero; \ding{51}: the candidate with lower FD in that space has lower mAP. CP: CellProfiler-target retrieval on regenerated six-channel pools, against Inception gFID; \textit{CellFlux} retrieves at chance ($p=0.34$). $^{\dagger}$: RGB latent generator, no native CellProfiler profile. $^{\ddagger}$: uniDINO is not computed on HUVEC512. Last row: within-rendering contrasts excluding zero.}
\label{tab:multispace_reversal}
\footnotesize
\setlength{\tabcolsep}{3pt}
\begin{tabular*}{\linewidth}{@{\extracolsep{\fill}}lcccccc@{}}
\hline
{\textbf{Comparison (IMPA96)}} & {\textbf{Inception}} & {\textbf{ConvNeXt}} & {\textbf{CLIP}} & {\textbf{DINOv2}} & {\textbf{uniDINO}} & {\textbf{CP}} \\
\hline
Released \textit{IMPA} $-$ \textit{CellFlux} (\textsc{CellFlux}) & \textbf{+7.4} \ding{51} & \textbf{+9.7} \ding{51} & \textbf{+4.5} \ding{51} & \textbf{+6.6} \ding{51} & \textbf{+13.7} \ding{51} & \textbf{+6.8} \ding{51} \\
SD3.5 $-$ Pixel (\textsc{MorphGen}) & \textbf{+5.3} \ding{51} & +0.9 \ding{51} & \textbf{\boldmath$-$3.0} \ding{55} & \textbf{\boldmath$-$2.0} \ding{55} & \textbf{\boldmath$-$15.5} \ding{55} & --$^{\dagger}$ \\
SD3.5 $-$ Pixel (\textsc{CellFlux}) & \textbf{+3.2} \ding{51} & $-$2.8 \ding{55} & $-$1.8 \ding{55} & $-$2.1 \ding{55} & \textbf{\boldmath$-$11.1} \ding{55} & --$^{\dagger}$ \\
SD3.5 $-$ Pixel (\textsc{IMPA}) & \textbf{+3.0} \ding{51} & \textbf{\boldmath$-$3.3} \ding{55} & +0.2 \ding{51} & +1.2 \ding{51} & \textbf{\boldmath$-$8.8} \ding{55} & --$^{\dagger}$ \\
SD3.5 $-$ Pixel (\textsc{FreeBridge}) & +2.1 \ding{51} & +3.0 \ding{51} & $-$0.2 \ding{55} & +0.6 \ding{51} & \textbf{\boldmath$-$10.0} \ding{55} & --$^{\dagger}$ \\
SD1.4 $-$ SD3.5 (\textsc{Recursion}) & \textbf{+3.4} \ding{51} & \textbf{+2.5} \ding{51} & $-$1.0 \ding{55} & +0.7 \ding{51} & +0.9 \ding{51} & --$^{\dagger}$ \\
\hline
Reversals that hold & 6/6 & 4/6 & 2/6 & 4/6 & 2/6 & 1/1 \\
HUVEC512: agree with FD & 61/62 & 70/75 & 64/68 & 69/69 & --$^{\ddagger}$ & --$^{\dagger}$ \\
\hline
\end{tabular*}
\end{table}

\paragraph{Our generators and the released models.} On IMPA96, our SD3.5 generator reaches 10.28\% mAP under the \textsc{CellFlux} rendering, close to \textit{IMPA}'s retrieval despite a higher gFID of 43.78. On HUVEC512, with the same SD1.4 VAE and \textsc{Recursion} rendering, our generator has lower gFID (16.88 vs.\ 32.35) and higher retrieval mAP (4.96\% vs.\ 2.42\%) than the released \textit{MorphoDiff} checkpoint, even though \textit{MorphoDiff}'s training included our evaluation batches~\citep{MorphoDiff}.

\paragraph{A third released model.} Table~\ref{tab:released_three} adds \textit{PhenDiff}, whose IMPA96 outputs are distributed with the \textit{CellFlux} release. \textit{CellFlux} has the lowest FD and the lowest retrieval of the three models in all five feature spaces. \textit{IMPA} and \textit{PhenDiff} are reversed in CLIP and DINOv2 only. With the \textit{IMPA}--\textit{CellFlux} pair of Table~\ref{tab:multispace_reversal}, 12 of the 15 comparisons among the released models are reversed.

\begin{table}[!htbp]
\centering
\caption{Among the three released IMPA96 models, \textit{CellFlux} has the lowest FD and the lowest retrieval in all five feature spaces. FD / mAP (\%) of the image pools distributed with the \textit{CellFlux} release; chance is 2.7\%. Differences: mAP (pp, first $-$ second); bold and \ding{51} as in Table~\ref{tab:multispace_reversal}, which gives \textit{IMPA} $-$ \textit{CellFlux}.}
\label{tab:released_three}
\footnotesize
\setlength{\tabcolsep}{3pt}
\begin{tabular*}{\linewidth}{@{\extracolsep{\fill}}lccccc@{}}
\hline
{\textbf{IMPA96, FD / mAP (\%)}} & {\textbf{Inception}} & {\textbf{ConvNeXt}} & {\textbf{CLIP}} & {\textbf{DINOv2}} & {\textbf{uniDINO}} \\
\hline
\textit{CellFlux} & 33.0 / 2.95 & 28.1 / 2.80 & 35.1 / 2.97 & 229.1 / 2.52 & 119.5 / 3.27 \\
\textit{IMPA} & 36.1 / 10.35 & 30.1 / 12.50 & 90.6 / 7.51 & 261.7 / 9.12 & 138.9 / 16.93 \\
\textit{PhenDiff} & 65.9 / 5.36 & 52.7 / 4.86 & 79.3 / 5.51 & 246.6 / 4.69 & 547.2 / 4.98 \\
\hline
\textit{PhenDiff} $-$ \textit{CellFlux} & \textbf{+2.4} \ding{51} & \textbf{+2.1} \ding{51} & \textbf{+2.5} \ding{51} & \textbf{+2.2} \ding{51} & +1.7 \ding{51} \\
\textit{IMPA} $-$ \textit{PhenDiff} & \textbf{+5.0} \ding{55} & \textbf{+7.6} \ding{55} & +2.0 \ding{51} & \textbf{+4.4} \ding{51} & \textbf{+12.0} \ding{55} \\
\hline
\end{tabular*}
\end{table}

\paragraph{BBBC021.} BBBC021~\citep{bbbc021} has three stains, which fill the RGB channels directly, so no rendering is involved. We regenerate \textit{CellFlux} and \textit{IMPA} from the checkpoints of the \textit{CellFlux} release on its 7,119 test images of 26 compounds and score them in the same five feature spaces (Table~\ref{tab:bbbc021}). We report retrieval by compound, as in the rest of the paper, and by mechanism of action (MoA). FD favors \textit{CellFlux} over \textit{IMPA} in all five spaces, by 1.4 to 4.1 times. By MoA, the two retrieve within 2 points of each other in Inception, DINOv2 and uniDINO; \textit{IMPA} retrieves 15.8 points better in ConvNeXt and \textit{CellFlux} 16.1 points better in CLIP. By compound, \textit{CellFlux} is ahead of \textit{IMPA} in every space, significantly in three, in agreement with FD.

\begin{table}[!htbp]
\centering
\caption{On BBBC021, FD favors \textit{CellFlux} over \textit{IMPA} in all five feature spaces, while their retrieval by MoA differs by less than 2 points in three of them. Both models are regenerated from the checkpoints of the \textit{CellFlux} release on the 7,119 test images of 26 compounds. MoA: the wells of the query compound are removed and real wells of other compounds with the same MoA are the positives (chance 12.1\%). Compound: retrieval as in the rest of the paper (chance 6.3\%). Differences in pp; bold and \ding{51} as in Table~\ref{tab:multispace_reversal}.}
\label{tab:bbbc021}
\footnotesize
\setlength{\tabcolsep}{3pt}
\begin{tabular*}{\linewidth}{@{\extracolsep{\fill}}lccccc@{}}
\hline
{\textbf{BBBC021}} & {\textbf{Inception}} & {\textbf{ConvNeXt}} & {\textbf{CLIP}} & {\textbf{DINOv2}} & {\textbf{uniDINO}} \\
\hline
\multicolumn{6}{@{}l}{FD} \\
\quad\textit{CellFlux} & 18.6 & 19.7 & 32.8 & 230.3 & 117.6 \\
\quad\textit{IMPA} & 35.7 & 27.3 & 115.8 & 311.4 & 485.9 \\
\hline
\multicolumn{6}{@{}l}{mAP by MoA (\%)} \\
\quad\textit{CellFlux} & 56.7 & 57.5 & 49.1 & 43.3 & 71.4 \\
\quad\textit{IMPA} & 57.1 & 73.3 & 32.9 & 45.2 & 69.8 \\
\quad\textit{IMPA} $-$ \textit{CellFlux} & +0.4 \ding{51} & \textbf{+15.8} \ding{51} & \textbf{\boldmath$-$16.1} \ding{55} & +1.9 \ding{51} & $-$1.6 \ding{55} \\
\hline
\multicolumn{6}{@{}l}{mAP by compound (\%)} \\
\quad\textit{CellFlux} & 59.4 & 59.2 & 52.5 & 37.6 & 75.9 \\
\quad\textit{IMPA} & 39.1 & 58.7 & 21.5 & 34.3 & 65.0 \\
\quad\textit{IMPA} $-$ \textit{CellFlux} & \textbf{\boldmath$-$20.4} \ding{55} & $-$0.5 \ding{55} & \textbf{\boldmath$-$31.1} \ding{55} & $-$3.3 \ding{55} & \textbf{\boldmath$-$10.9} \ding{55} \\
\hline
\end{tabular*}
\end{table}

\subsection{Logged Training Cost}
\label{app:generator-logged-cost}

Training times use a full NVIDIA H100 (80GB), with activation checkpointing for both representations; latent times report the median of available H100 runs; SD1.4 and FLUX.1 on IMPA96 use the time of the VAEs with the same latent width.
L40S runs contribute only to quality comparisons.
Logged time covers data loading, optimization, logging, and intermediate checkpointing and monitoring, excluding queueing, cache preparation, the final checkpoint write, generation, and evaluation.
One-time HUVEC512 encoding takes 0.38 hours for the SD1.4--\textsc{Recursion} run, in addition to 5.74 training hours; this single run differs from the per-VAE medians in Fig.~\ref{fig:training-routes}a. The 300k pixel trajectory takes 83.56 training hours.

\subsection{Per-update Cost}
\label{app:generator-profiling}

Table~\ref{tab:generator-runtime} compares 100k checkpoints on the same H100 with batch size 64 and the training settings above.
Each measurement starts from the 100k checkpoint and a fresh AdamW optimizer.
After ten warm-up updates, we report the median GPU-synchronized time over three 20-update blocks, with either the training loader or a batch already on the GPU.
Operation counts cover matrix products and convolutions in forward, backward, and checkpoint recomputation, counting each multiply--add as two operations; they exclude elementwise operations, normalization, and optimizer updates.
VAE encoding and decoding are excluded.

\begin{table}[!htbp]
\centering
\caption{Operation counts and update times on the same H100 at batch size 64. Both latent models use \textsc{Recursion}; resident inputs exclude loading and host-to-device transfer.}
\label{tab:generator-runtime}
\small
\setlength{\tabcolsep}{4pt}
\renewcommand{\arraystretch}{1.1}
\begin{tabular*}{\linewidth}{@{\extracolsep{\fill}}lrrr@{}}
\hline
\textbf{Representation} & \textbf{TFLOPs/update} & \textbf{Loader (ms)} & \textbf{Resident (ms)} \\
\hline
Pixel, six channels & 66.83 & 996.4 & 985.4 \\
SD1.4 latent, four channels & 46.71 & 205.6 & 205.4 \\
SD3.5 latent, 16 channels & 46.72 & 205.8 & 205.3 \\
\hline
\end{tabular*}
\end{table}

The pixel model uses $1.43\times$ the counted operations and $4.85\times$ the update time of SD1.4.
Removing loading and host-to-device transfer reduces pixel update time by 1.1\%.
A separate five-update profiler trace attributes 88.6\% of the pixel--SD1.4 kernel-time difference to the dense decoder, including its projections, normalization, modulation, MLPs, and spatial convolutions.
These ratios are specific to the tested implementations.

\clearpage
\section{Visualization}
\label{app:visualization}

\begin{figure}[p]
\centering
\includegraphics[width=\linewidth]{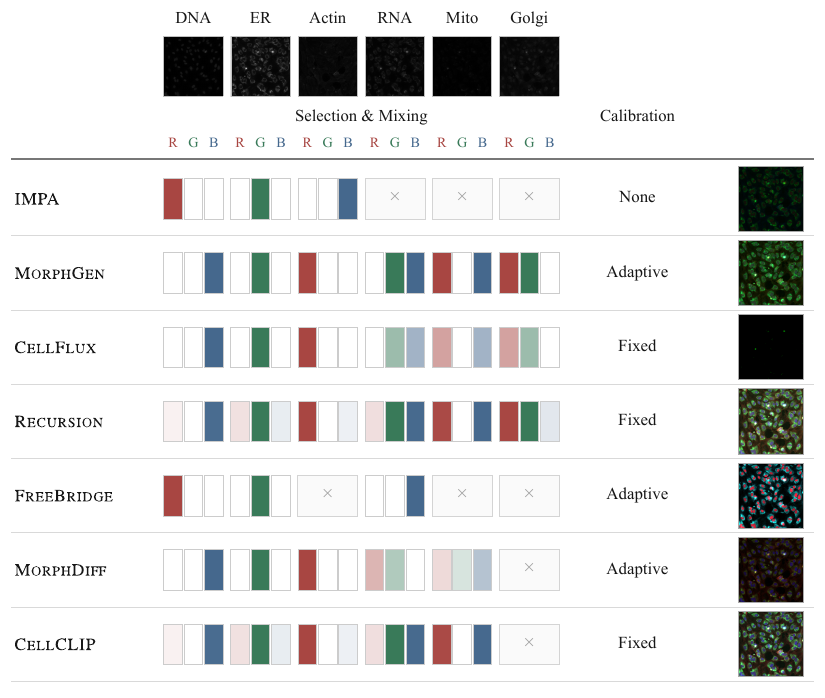}
\caption{Rendering protocols on HUVEC512. The six stains (top) and seven RGB outputs (right) come from the same 512 $\times$ 512 treated training site, HUVEC-01\_1\_D21\_1 (siRNA s29185). Selection: $\times$ marks an omitted stain. Calibration: Fixed and Adaptive denote preset and image-dependent intensity scaling. Mixing: the colored blocks show RGB coefficients relative to the largest coefficient within each protocol; white indicates zero. Gains, offsets and clipping are not encoded by the blocks. Native stains use a fixed 0--255 display range; RGB outputs receive no additional contrast adjustment.}
\label{fig:protocol-protocols-huvec-01}
\end{figure}

\begin{figure}[p]
\centering
\includegraphics[width=\linewidth]{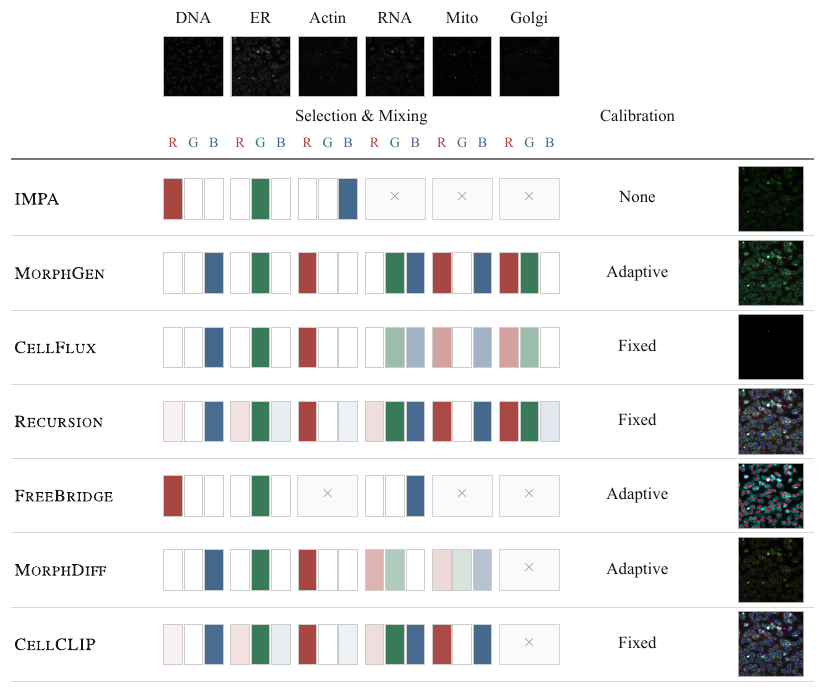}
\caption{Rendering protocols on HUVEC512. The six stains (top) and seven RGB outputs (right) come from the same 512 $\times$ 512 treated training site, HUVEC-16\_1\_K10\_1 (siRNA s27192). Legend as in Fig.~\ref{fig:protocol-protocols-huvec-01}.}
\label{fig:protocol-protocols-huvec-02}
\end{figure}

\begin{figure}[p]
\centering
\includegraphics[width=\linewidth]{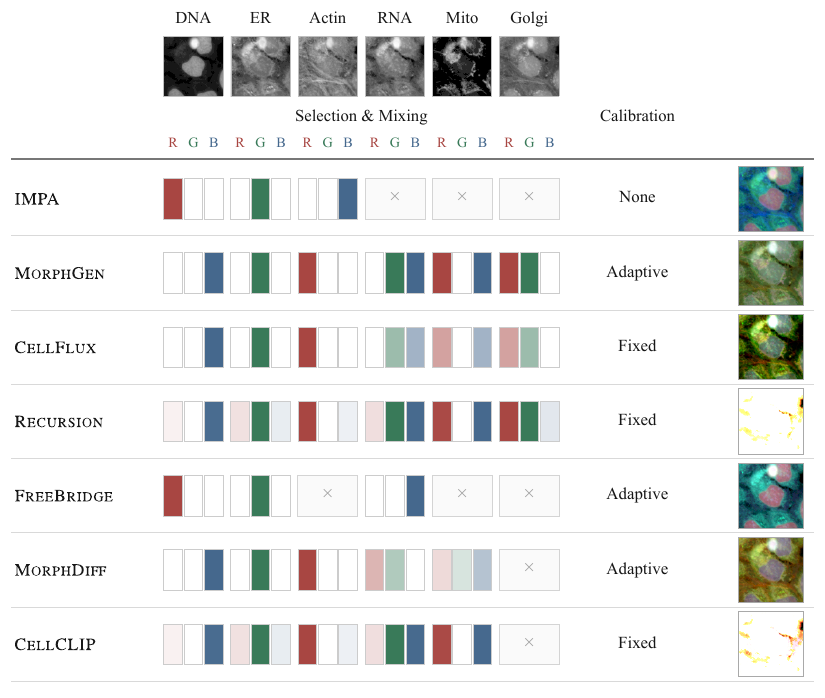}
\caption{Rendering protocols on IMPA96. The six stains (top) and seven RGB outputs (right) come from the same 96 $\times$ 96 treated training crop, U2OS-01\_1\_F08\_s1\_59 (target gene KIAA0100). Legend as in Fig.~\ref{fig:protocol-protocols-huvec-01}.}
\label{fig:protocol-protocols-impa-01}
\end{figure}

\begin{figure}[p]
\centering
\includegraphics[width=\linewidth]{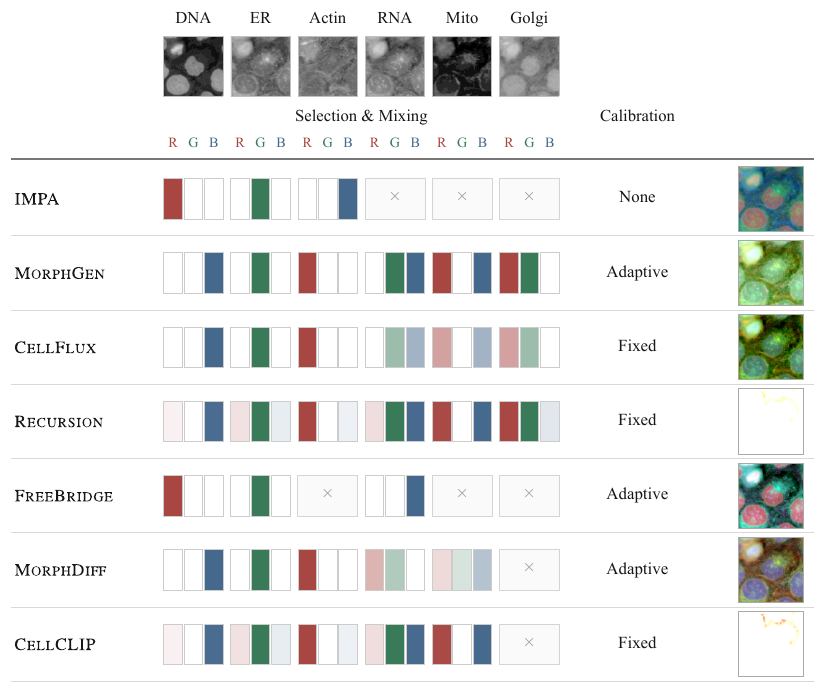}
\caption{Rendering protocols on IMPA96. The six stains (top) and seven RGB outputs (right) come from the same 96 $\times$ 96 treated training crop, U2OS-03\_4\_J05\_s1\_56 (target gene ALDH1L1). Legend as in Fig.~\ref{fig:protocol-protocols-huvec-01}.}
\label{fig:protocol-protocols-impa-02}
\end{figure}

\begin{figure}[p]
  \centering
  \includegraphics[width=\linewidth]{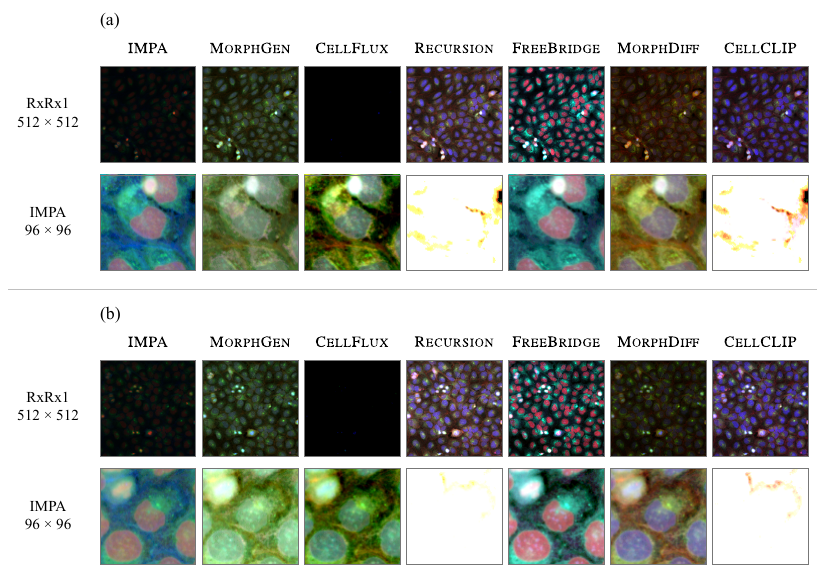}
  \caption{Seven rendering protocols applied to raw RxRx1 U2OS sites and their corresponding IMPA96 crops. Within each pair, the two releases share the experiment, plate, well, and site identifiers. (a) Raw site U2OS-01\_1\_F08\_1 and crop U2OS-01\_1\_F08\_s1\_59 (target gene KIAA0100). (b) Raw site U2OS-03\_4\_J05\_1 and crop U2OS-03\_4\_J05\_s1\_56 (target gene ALDH1L1). Each panel shows the complete $512\times512$ site or $96\times96$ released crop, without additional brightness or contrast adjustment.}
  \label{fig:matched-rxrx1-impa}
\end{figure}

\paragraph{Rendering protocols.}
Figures~\ref{fig:protocol-protocols-huvec-01}--\ref{fig:protocol-protocols-impa-02} compare seven rendering protocols on two HUVEC512 sites and two IMPA96 crops, alongside their stain selection, intensity calibration, and RGB mixing. For each dataset, we use the first and last entries of a ten-image set sampled from its treatment training split for the protocol visualizations; neither image intensities nor evaluation scores were used for selection. The six native channels use a fixed grayscale display range of 0--255, and the RGB outputs are shown without additional brightness or contrast adjustment.
\textsc{CellFlux} produces near-black regions on HUVEC512, whereas \textsc{Recursion} produces large near-white regions on IMPA96. These comparisons transfer the mappings across input domains: the published RxRx1 use of \textsc{CellFlux} relies on IMPA-preprocessed U2OS crops~\citep{cellfluxV1,palma2025predicting}, while \textsc{Recursion} uses the fixed gains supplied for raw sites in the RxRx1 visualization code.\footnote{\url{https://github.com/recursionpharma/rxrx1-utils}} Under these transfers, the fixed offset and clipping in \textsc{CellFlux} suppress low raw intensities, and the fixed gains and clipping in \textsc{Recursion} produce near-white regions in bright preprocessed inputs. Appendix Table~\ref{tab:rendering_pixel_stats} reports the dataset-level near-black and near-white pixel fractions over the full HUVEC512 and IMPA96 training sets, including controls.
\paragraph{Corresponding RxRx1 inputs.} Figure~\ref{fig:matched-rxrx1-impa} pairs the two IMPA96 crops above with their raw RxRx1 U2OS sites, matched by experiment, plate, well, and site identifiers. This comparison keeps the cell type and acquisition fixed.
In both examples, \textsc{CellFlux} shows cellular structure in the released crops and produces near-black renderings of the raw sites. \textsc{Recursion} shows cellular structure in the raw sites and produces large near-white regions in the crops. The full $512\times512$ sites and $96\times96$ crops differ in spatial extent as well as preprocessing; the released metadata inspected here does not provide crop coordinates, so this comparison does not isolate preprocessing alone.

\begin{figure}[p]
\centering
\includegraphics[page=1,width=\linewidth]{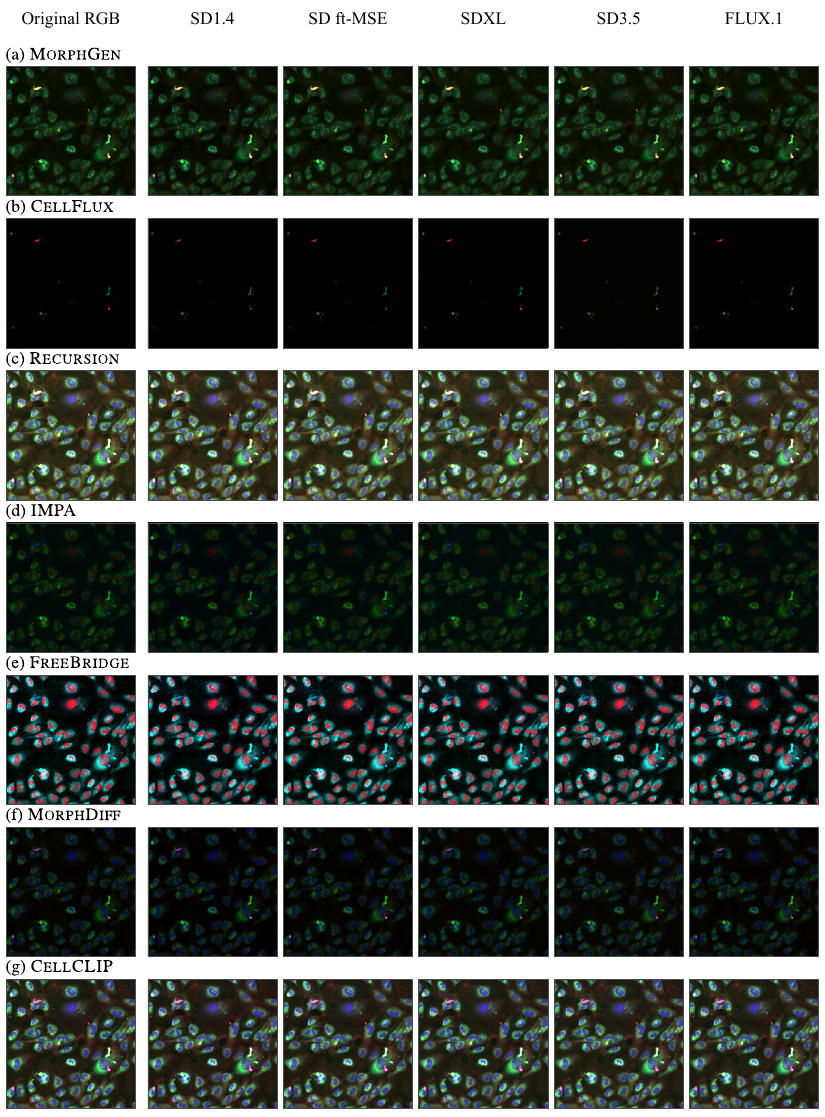}
\caption{VAE reconstruction of one HUVEC512 treatment image (siRNA s21486; HUVEC-02\_4\_E16\_1). Each subfigure applies one rendering protocol to the same source image and shows its original RGB representation followed by five frozen VAE reconstructions. All panels retain the complete $512\times512$ field and the saved RGB intensities, without additional contrast normalization. Reconstructions use the posterior mode.}
\label{fig:reconstruction-huvec-1}
\end{figure}

\begin{figure}[p]
\centering
\includegraphics[page=1,width=\linewidth]{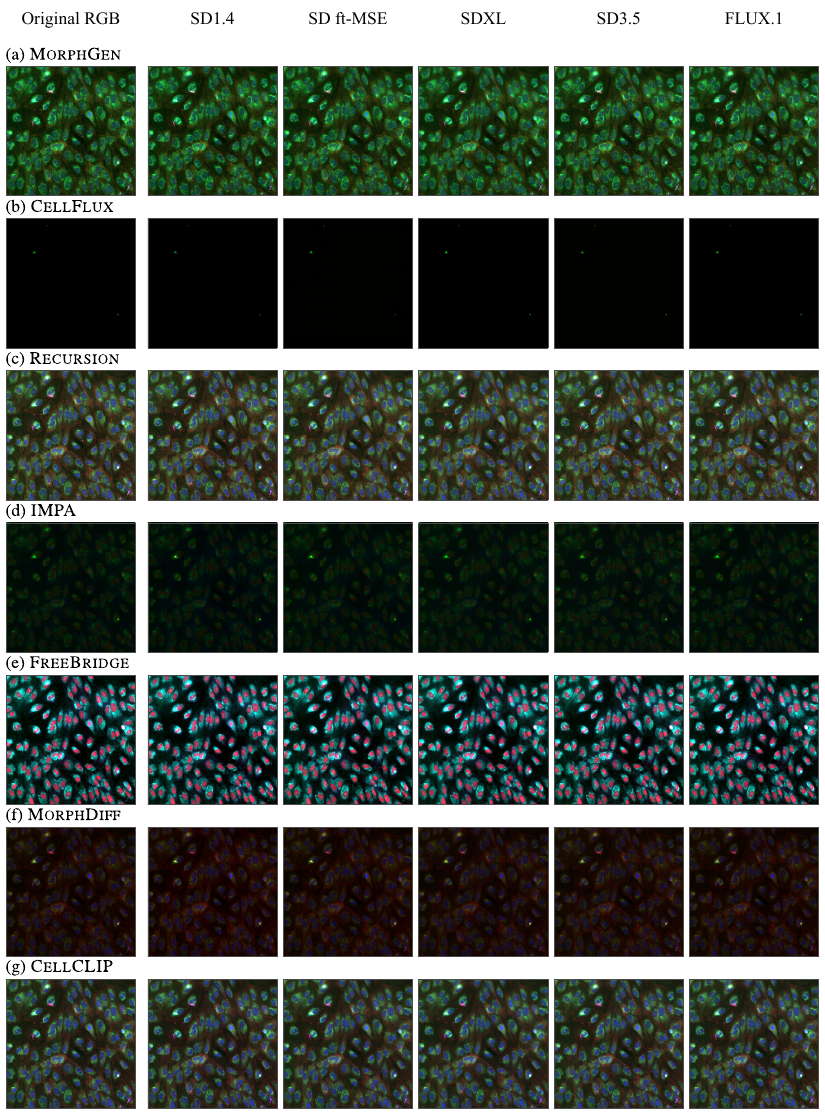}
\caption{VAE reconstruction of one HUVEC512 treatment image (siRNA s19391; HUVEC-11\_1\_O11\_1). Layout as in Fig.~\ref{fig:reconstruction-huvec-1}.}
\label{fig:reconstruction-huvec-2}
\end{figure}

\begin{figure}[p]
\centering
\includegraphics[page=1,width=\linewidth]{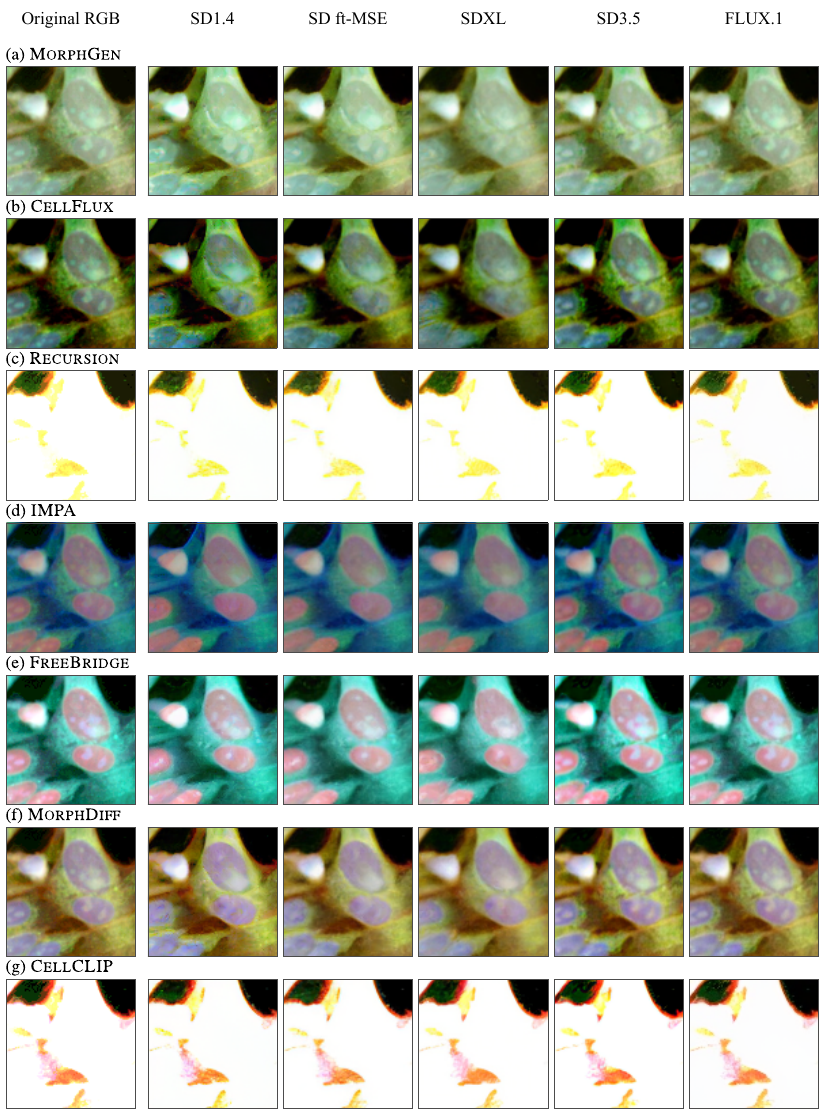}
\caption{VAE reconstruction of one IMPA96 treatment image (target gene SDS; U2OS-01\_2\_J08\_s1\_26). Layout as in Fig.~\ref{fig:reconstruction-huvec-1}, with the complete $96\times96$ field.}
\label{fig:reconstruction-impa-1}
\end{figure}

\begin{figure}[p]
\centering
\includegraphics[page=1,width=\linewidth]{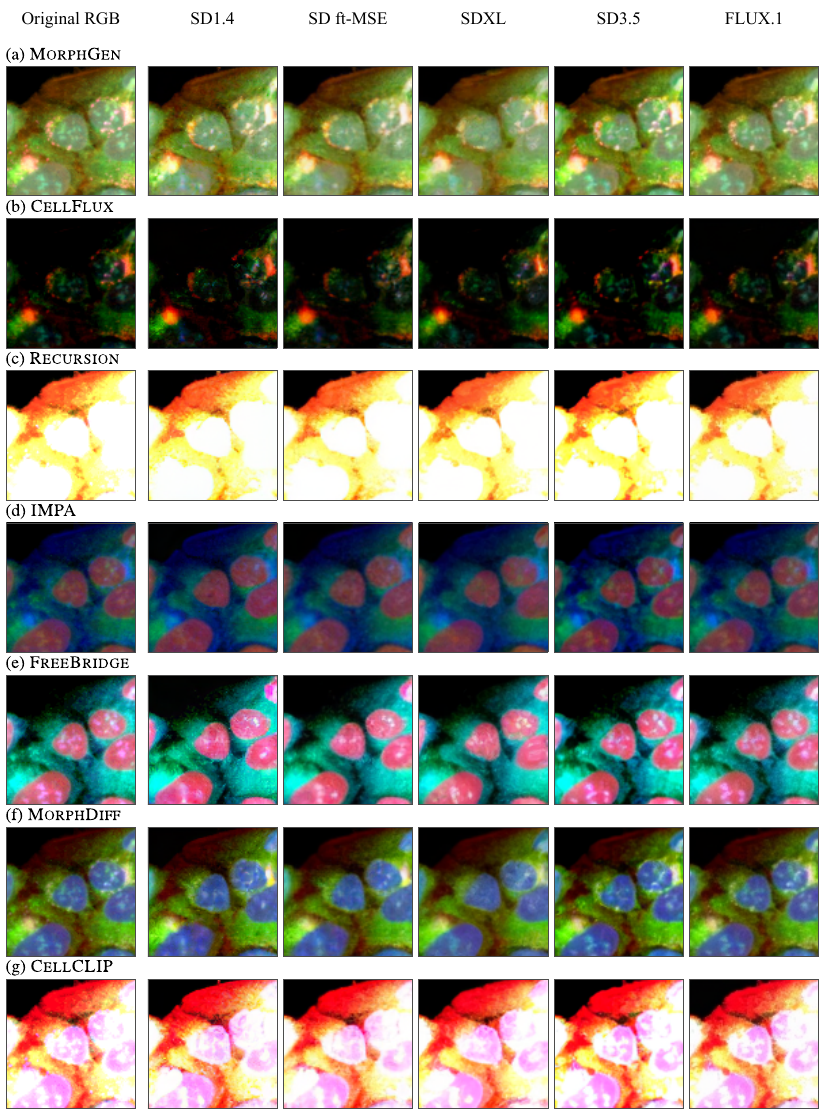}
\caption{VAE reconstruction of one IMPA96 treatment image (target gene NPRL2; U2OS-02\_4\_E17\_s1\_41). Layout as in Fig.~\ref{fig:reconstruction-huvec-1}, with the complete $96\times96$ field.}
\label{fig:reconstruction-impa-2}
\end{figure}

\paragraph{VAE reconstruction.} Figures~\ref{fig:reconstruction-huvec-1}--\ref{fig:reconstruction-impa-2} compare each protocol's rendered input with reconstructions from five frozen VAEs using the posterior mode. During the paired reconstruction evaluation, we sampled 16 images per dataset from the training split and saved their rendered inputs and VAE reconstructions for visualization.
From this pool, we select two treatment images per dataset, requiring different perturbations and batches within each dataset; selection uses metadata only. These inputs differ from those in the rendering figures. Within each row, all five VAEs reconstruct the same rendered input, and every panel retains its full $512\times512$ site or $96\times96$ crop.
The panels display the 8-bit RGB arrays supplied as input or saved after reconstruction, without additional brightness or contrast adjustment.

\begin{figure}[p]
\centering
\includegraphics[width=\linewidth]{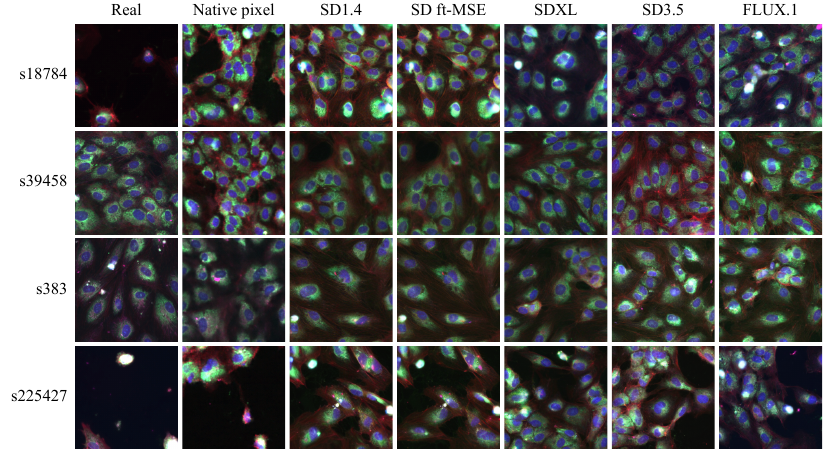}
\caption{Visualization of HUVEC512 generation under \textsc{CellCLIP}. Rows show four siRNA conditions. Columns show real held-out images, native pixel generation, and five RGB latent generators at 100k updates. Real and native pixel images use the \textsc{CellCLIP} rendering; latent models are trained with it. Each panel shows the central $256\times256$ crop of its $512\times512$ image at its own resolution.}
\label{fig:generation-huvec-protocols-4}
\end{figure}

\paragraph{Generation.}
Figure~\ref{fig:generation-huvec-protocols-4} compares held-out HUVEC512 images with outputs from the pixel-space model and five RGB latent generators at 100k updates. We show four siRNA conditions in the \textsc{CellCLIP} RGB space. Real and generated examples share the same perturbation label but have no spatial correspondence.

\clearpage
\clearpage
\clearpage
\clearpage

\clearpage

\clearpage

\clearpage

\clearpage

\clearpage

\clearpage

\end{document}